%% file: main.tex
\documentclass[10pt]{article}
\usepackage{paper}
\usepackage[above]{placeins}
\usepackage{needspace}

\definecolor{noteorange}{HTML}{C2410C}

\newtcolorbox{draftnote}{
  enhanced, colback=white, colframe=paperline, boxrule=0.6pt,
  borderline={0.6pt}{0pt}{paperline,dashed}, frame hidden,
  arc=2pt, left=6pt, right=6pt, top=4pt, bottom=4pt,
  fontupper=\small\color{paperink}, before skip=4pt, after skip=6pt
}

\renewcommand{\PaperTitle}{MoRA-World: A World Robots Can Practice In}
\renewcommand{\PaperAuthors}{%
  \raisebox{-0.10pt}{\includegraphics[height=15.5pt]{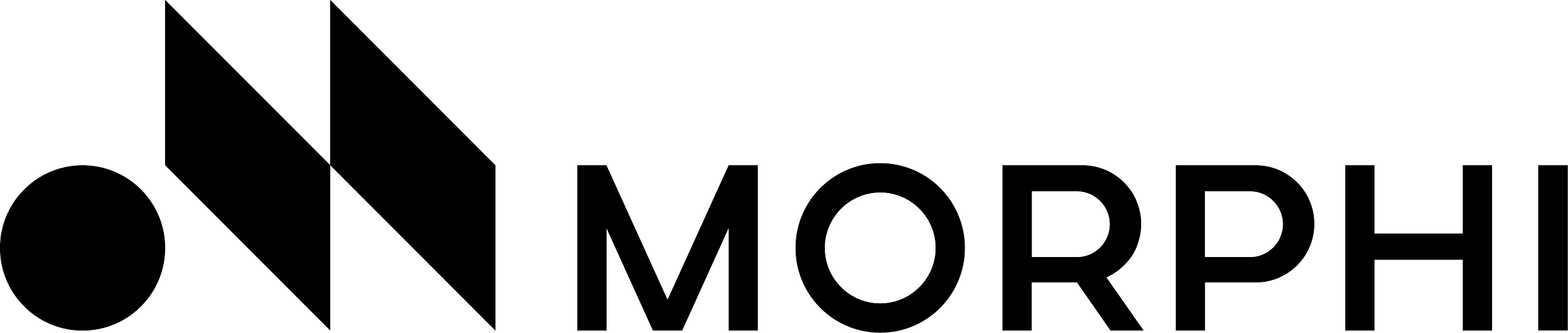}}%
  \hspace{4.6pt}World Model Team{\normalfont\normalsize\footnotemark[2]}}
\renewcommand{\PaperAffiliation}{}
\renewcommand{\PaperContributions}{}
\renewcommand{\MarginMark}{}

\renewcommand{\PaperAbstract}{%
Robot learning depends on environments in which to collect data, train policies, and evaluate their performance. On real robots, hardware costs and repeated scene resets make it difficult to run many trials in parallel. We present \emph{MoRA-World}, a hybrid neural simulator that combines video generation with explicit 3D guidance ranging from projected gripper trajectories to full simulated scenes. Given this guidance and initial images, a video model built on MiniMax H3 predicts how objects in the scene respond to the robot's actions and renders synchronized head and wrist views. A shared action space for \textbf{cross-embodiment control} lets us pretrain MoRA-World on over 5,000 hours of manipulation video spanning seven robot platforms and human hands. A 3D viewpoint memory helps preserve scene details across revisits. We adapt the pretrained model for causal autoregressive generation and distill it to four denoising steps per video chunk, enabling \textbf{live VR teleoperation} at 24\,fps. In \textbf{closed-loop evaluation}, a policy acts on the rendered views, and a physics engine updates the scene in response. For \textbf{policy learning}, we introduce One $\rightarrow$ Many $\rightarrow$ Photorealistic (OMP). A coding agent translates a single demonstration into a task program that plans motions for new layouts and replans after failures. OMP pairs each trajectory verified in simulation with observations rendered by MoRA-World. Across three tabletop and two mobile tasks, mean real-robot success rose from 18\% for the baseline policies to 66\% for policies trained or fine-tuned with OMP data. We hope this hybrid approach paves the way for robot learning at scale, turning limited real-world experience into a rich diversity of simulated interactions for policy learning and evaluation.}

\metadata{Project}{https://morphi-ai.github.io/world-engine/}
\metadata{Code}{https://github.com/morphi-ai/MoRA-World}

\begin{document}

\begingroup
\renewcommand{\thefootnote}{\fnsymbol{footnote}}
\begin{figure}[!t]
  \papermaketitle{%
    \safegraphic[width=\linewidth]{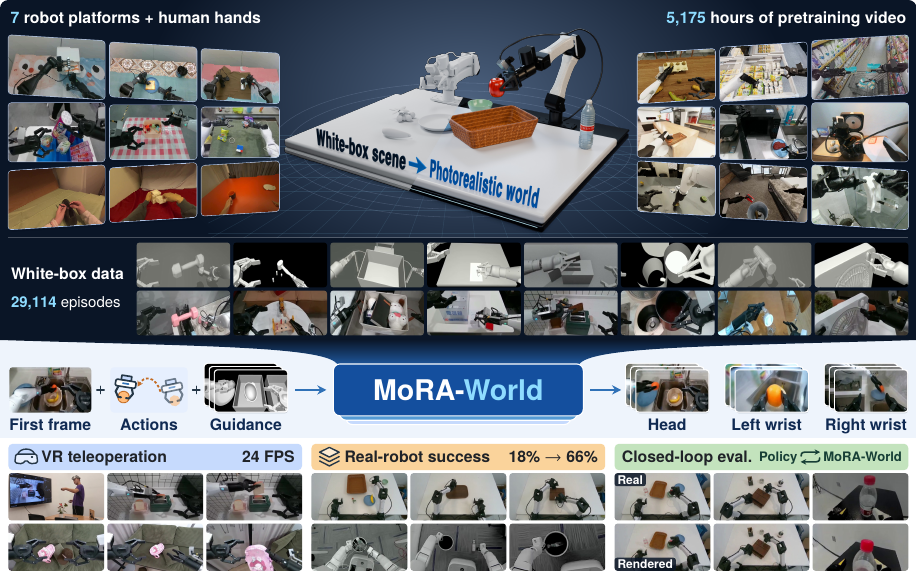}{0.28\textheight}%
    \caption{\textbf{MoRA-World bridges physical simulation and photorealistic video generation.} Trained on videos of human and robot manipulation, MoRA-World combines explicit 3D guidance with learned visual priors to render synchronized head and wrist views in response to robot actions. This hybrid neural simulator supports real-time VR teleoperation, policy learning, and closed-loop evaluation.\label{fig:teaser}}
  }
\end{figure}
\footnotetext[2]{See the \hyperref[sec:contributors]{Contributors} section for the full list of authors.}
\endgroup

{\color{paperink}\textbf{Abstract.} \PaperAbstract\par}
\clearpage

\input{articles/01_introduction}
\input{articles/02_related_work}

\input{articles/04_data}
\input{articles/05_model}
\input{articles/06_realtime}
\input{articles/07_omp}
\input{articles/08_experiments}
\begingroup
\setlength{\parskip}{0.46em}
\FloatBarrier
\input{articles/09_limitations}
\clearpage
\setlength{\parskip}{1em}
\linespread{1.08}\selectfont
\input{articles/10_conclusion}\par

\input{articles/11_contributors}
\endgroup

\beginpaperappendix
\AddToHook{cmd/subsection/before}{\Needspace{5\baselineskip}}

\input{articles/A_implementation}
\input{articles/B_data_details}
\input{articles/C_omp_details}

\renewcommand{\bibfont}{\small\interlinepenalty=10000\relax}
\setlength{\bibsep}{2.7pt plus 0.5pt minus 0.5pt}
\clearpage
\bibliographystyle{plainnat}
\bibliography{references}

\end{document}

%% file: articles/01_introduction.tex
\section{Introduction}
\label{sec:intro}

Robot learning depends on the diversity of the environments in which we collect data, train policies, and test how well they generalize. In fruit sorting, shifting a basket by just a few centimeters changes both the path the gripper must take to clear the rim and what the wrist camera sees. Exploring these variations on hardware requires repeated scene resets, and running trials in parallel requires additional robots.

Simulation lets us vary layouts at scale, but the value of each trial depends on whether the robot sees the physical consequences of its actions. Physics simulators predict contacts and object motion \citep{todorov2012mujoco,xiang2020sapien,mittal2023orbit,mu2025robotwin}, but reproducing the appearance of a real scene requires detailed models of materials and lighting. Video world models learn to generate realistic observations from human and robot recordings \citep{gao2026dreamdojo,nvidia2026cosmossim}, yet the geometry of a grasp can differ across views, and objects can change appearance when a camera returns \citep{duan2026echo}. Our approach is to ground video generation in the geometry and motion that a physics simulator can provide. The video model then infers the interactions that this guidance leaves unspecified and renders photorealistic observations from each camera's viewpoint.

We present \textbf{MoRA-World}, a \emph{hybrid neural simulator} for robot manipulation built on MiniMax H3 \citep{minimax2026h3}. MoRA-World accepts four levels of structural guidance, from projected gripper trajectories (L1) to untextured views of the robot (L2), the robot and manipulated objects (L3), or the full scene (L4). Initial images supply the appearance of the scene. MoRA-World combines these images with the structural guidance and the robot's actions to generate synchronized camera views (\Cref{fig:teaser}). Because the same grasp requires different joint motions across robots, we express actions as hand and gripper motions in camera coordinates. This common representation lets us learn from over 5,000 hours of manipulation video spanning seven robot platforms and human hands.

For policy learning, we introduce \textbf{OMP} (One $\rightarrow$ Many $\rightarrow$ Photorealistic). A coding agent translates a single demonstration into a task program that describes motions relative to objects. When we move the basket, the program computes a new path that clears its rim. OMP verifies the trajectory in simulation, and MoRA-World renders the views the robot would see along the way. OMP also generates examples of recovery by replanning from states observed during failed attempts. A demonstration captures one way to perform a task. Through practice in simulation, robots can learn which aspects of a skill carry over to new situations and which they need to adapt.

We make three contributions.
\begin{itemize}
\item \textbf{Cross-embodiment simulation with multi-granularity guidance.} MoRA-World supports four levels of structural guidance and a shared action space for single-arm, dual-arm, and mobile robots as well as human hands.
\item \textbf{Long-horizon consistency and real-time interaction.} Camera-aware attention aligns head and wrist views, and a 3D memory retrieves past observations based on the overlap between camera fields of view. The distilled model supports minute-long rollouts. We deploy it for live VR teleoperation at 24\,fps and use a four-step renderer in our closed-loop mobile manipulation experiments.
\item \textbf{Policy learning and evaluation.} OMP improved real-robot success across five tasks. For fruit sorting and bottle placement, policies trained on 25 OMP trajectories per task succeeded in more held-out layouts than those trained on the same number of real demonstrations. We also compare closed-loop policy performance in simulation and on hardware under matched initial conditions.
\end{itemize}

%% file: articles/02_related_work.tex
\section{Related Work}
\label{sec:related}

\paragraph{Interactive and long-horizon consistent world models.}
World models learn how an environment evolves under actions, incrementally rendering future observations as control inputs arrive.
This paradigm has been widely demonstrated across game engines, open-world environments, and physical-AI simulation~\citep{valevski2025diffusion,alonso2024diffusion,bruce2024genie,decart2024oasis,che2025gamegen,guo2025mineworld,zhang2025matrix,nvidia2026cosmossim}.
Among continuous control signals, camera pose is the most common interface and is typically injected via extrinsics or pixel-aligned Pl\"ucker ray embeddings~\citep{wang2024motionctrl,he2024cameractrl}, or directly encoded as relative projective positional encoding inside self-attention~\citep{li2025prope}.
More recently, coding world models have emerged, using executable code to maintain explicit environment states and rules for planning or visual rendering~\citep{tang2024worldcoder,lehrach2026code,chen2026code}, though most still target game environments.
To achieve real-time interaction, video world models have progressed through three stages: bidirectional video diffusion provides strong spatiotemporal priors but cannot run online; causal autoregressive and chunk-wise streaming generation removes dependence on future frames~\citep{chen2024diffusion,yin2025slow,teng2025magi,chen2025skyreels,duan2026echo}; and consistency or distribution-matching distillation (DMD) reduces denoising to only a few steps~\citep{song2023consistency,luo2023latent,yin2024dmd,yin2024improved}.
However, long autoregressive rollouts still suffer from error drift and history forgetting.
To address this, recent methods curb exposure bias through self-generated history training, attention sinks, and gradient propagation through memory writes~\citep{huang2025selfforcing,cui2026self,liu2026rolling,zhuang2026sgf}, while preserving scene coherence across revisits via frame compression or external view memory~\citep{henschel2025streamingt2v,zhang2026frame,xiao2026worldmem,yu2025context,li2025vmem}.
In this work, we focus on the embodied domain, emphasizing cross-embodiment unification and multi-granularity structural guidance, while incorporating advances from general video world models---4-step distillation for 45\,Hz VR teleoperation and 3D frustum-overlap memory retrieval---to ensure efficient, consistent, long-horizon rendering.

\paragraph{World simulators for robotics.}
Applying world models to robotic manipulation raises challenges beyond visual realism, including fine contact dynamics, multi-view synchronization, diverse robot morphologies, and limited real-world robot data.
To handle kinematic and interface differences across platforms, prior work learns unified dynamics using unsupervised latent actions from unlabeled video~\citep{schmidt2024learning,ye2025latent,bu2025univla} or shared end-effector and camera-frame action spaces.
Because real teleoperation data remain scarce, recent studies also leverage large-scale egocentric human manipulation videos through latent planning, 3D hand tracking, or human-video pretraining to transfer interaction priors to robots~\citep{wang2023mimicplay,kareer2025egomimic,hoque2025egodex,gao2026dreamdojo}.
Building on these advances, robotic world models now support visual planning~\citep{wu2023daydreamer,du2023learning,black2024zero,ko2024learning,zhou2024robodreamer}, action-conditioned manipulation prediction and synthetic trajectory generation~\citep{yang2023learning,wu2024ivideogpt,zhu2025irasim,cheang2024gr,hu2024video,huang2026enerverse,agarwal2025cosmos,jang2025dreamgen}, and closed-loop policy evaluation before hardware deployment~\citep{jiang2025enerverse,li2025worldeval,guo2026ctrl,nvidia2026cosmossim}.
Yet these downstream applications set a high bar for control accuracy and physical realism, which purely pixel-based models conditioned only on actions or latent codes struggle to meet consistently.
In this work, we therefore adopt a hybrid modeling approach that integrates a unified 20-D camera-frame action space---shared by robot grippers and human hands---with multi-granularity explicit 3D geometric guidance covering gripper traces, robot arms, manipulated objects, and full scenes within a single model, anchoring contact motion with geometry while generating realistic appearance and enabling generalization to unseen embodiments.

\paragraph{Real-to-sim-to-real.}
Unlike purely generative world models, real-to-sim-to-real pipelines reconstruct real scenes into interactive simulators to scale training data or test policies before deploying them back to hardware.
For scene reconstruction, prior work builds physics-enabled digital twins and aligned evaluation benchmarks from real captures~\citep{torne2024reconciling,chen2024urdformer,mu2025robotwin,li2024evaluating}, or pairs 3D Gaussian Splatting with physics engines for higher rendering fidelity~\citep{qureshi2025splatsim,li2024robogsim,abou2024physically,yu2025real2render2real}, though asset creation and dynamic occlusions remain limiting factors.
Given a reconstructed scene, demonstration augmentation systems expand a small set of human trajectories into diverse layouts via trajectory replay, re-planning, point-cloud editing, or LLM-driven task generation~\citep{mandlekar2023mimicgen,jiang2025dexmimicgen,xue2025demogen,wang2024cyberdemo,wang2024gensim,wang2023robogen,chen2025robotwin2}.
Transferring the resulting policies to RGB hardware still requires closing the visual sim-to-real gap, which prior methods tackle with domain randomization~\citep{tobin2017domain}, GAN-based translation~\citep{rao2020rl,ho2021retinagan}, diffusion-based visual augmentation~\citep{mandi2022cacti,chen2023genaug,yu2023scaling,chen2024rovi,chen2024mirage}, or physics-guided generative rendering~\citep{yu2024learning,alhaija2025cosmos}; however, maintaining multi-view consistency and decoupling rendering from physics rollouts remain challenging.
In contrast, OMP keeps physical interactions in simulation while rendering synchronized multi-view observations with a learned world model, so verified trajectories can be re-rendered as the renderer improves, with closed-loop validation on a real dual-arm robot.

%% file: articles/04_data.tex
\section{Data}
\label{sec:data}

\subsection{Pretraining Mixture}
\label{sec:pretraining-mixture}

\begin{figure}[!t]
  \centering
  \safegraphic[width=\linewidth]{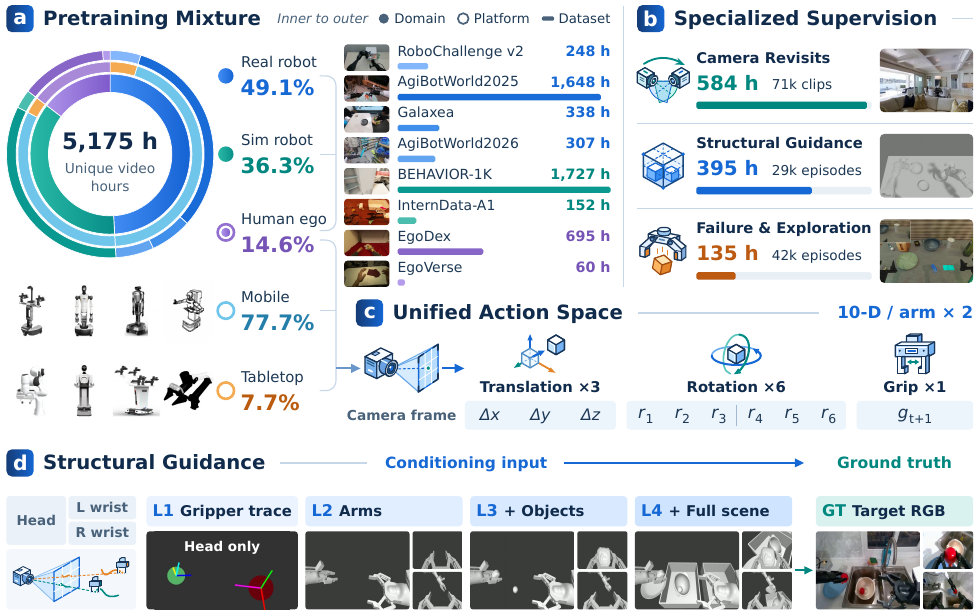}{0.44\textheight}
  \caption{\textbf{MoRA-World data overview.} (a)~Pretraining mixture (5,175\,h across eight human and robot datasets; 8.1M candidate 73-frame windows) by domain, source, and embodiment mobility. (b)~Three specialized supervision corpora for view memory, structural guidance, and failure and exploration (may reuse source clips). (c)~Unified 20-D camera-frame bimanual action space shared across robot and human embodiments. (d)~Four structural-guidance levels from single-view L1 gripper traces to three-view L2--L4 white-box renders, paired with target RGB.\label{fig:data}}
\end{figure}

Our data ecosystem combines a 5,175-hour pretraining corpus ($\sim$470k unique episodes, 8.1M candidate 73-frame windows across eight human and robot manipulation datasets) with three specialized supervision collections targeting multi-granularity structural guidance (\Cref{sec:structural-guidance-data}), camera-revisit view memory (\Cref{sec:revisit-data}), and simulated failure and exploration (\Cref{sec:failure-data}), summarized in \Cref{fig:data}. Pretraining totals count unique recordings in the 90\% Stage~1 pool (per-source accounting in \Cref{tab:pretrain-sources}, \Cref{app:data-processing}; per-stage sampling budgets in \Cref{tab:stages}), whereas the specialized collections may draw from overlapping source clips.

\textbf{Source balance and platform mobility.} \Cref{fig:data}a and \Cref{tab:pretrain-sources} summarize the eight datasets, spanning seven robot platforms (five real, two simulated) and human hands.
\begin{itemize}
  \item \emph{Real robot manipulation ($\sim$2.5k\,h, 49.1\%):} wheeled dual-arm and mobile corpora on AgiBot~G1 (AgiBotWorld2025 \citep{bu2025agibot}), Galaxea~R1~Lite (Galaxea \citep{jiang2025galaxea}), and AgiBot~G2 (AgiBotWorld2026 \citep{agibot2026world}), paired with tabletop dual-arm demonstrations on ALOHA and DOS-W1 from RoboChallenge~v2 \citep{yakefu2025robochallenge}.
  \item \emph{Simulated robot manipulation ($\sim$1.9k\,h, 36.3\%):} long-horizon mobile household tasks on Galaxea~R1~Pro from BEHAVIOR-1K \citep{li2024behavior1k} and tabletop manipulation on simulated Genie-1 from InternData-A1 \citep{tian2025interndata}.
  \item \emph{Egocentric human manipulation ($\sim$755\,h, 14.6\%):} head-mounted recordings from EgoDex \citep{hoque2025egodex} and EgoVerse \citep{punamiya2026egoverse}, providing dexterous hand--object contact priors that transfer across embodiments.
\end{itemize}
Mobile and wheeled dual-arm robots account for 77.7\% of pretraining hours, head-mounted human recordings for 14.6\%, and tabletop robots for 7.7\%. We standardize all eight datasets to a single head or egocentric camera and a 20-D action space, reserving a disjoint 10\% evaluation split (\Cref{sec:data-processing}).

\subsection{Structural Guidance Data}
\label{sec:structural-guidance-data}

Real robot recordings provide RGB frames, joint states, and camera calibrations, but no 3D scene aligned with the video. To supply geometry-only conditioning without leaking color or texture, we reconstruct a replayable, untextured white/light-gray 3D scene for each episode ($\sim$395\,h, $\sim$29k episodes) and render it through the episode's calibrated cameras.

\textbf{Four nested granularities.} The four pixel-aligned levels share actions and viewpoints (\Cref{fig:data}d). L1 projects end-effector poses into a head-camera gripper trace without simulation. Synchronized three-view renders add the robot arms at L2, moving objects at L3, and static surfaces and fixtures at L4.

\textbf{Task-level batch production and quality control.} Because episodes of the same task share assets and kinematics, a coding agent models and validates each task once before scaling to all episodes in batch (\Cref{fig:whitebox-pipeline}, \Cref{app:whitebox-data}): versioned robot and three-view camera alignments (\textbf{L2}) are reused across tasks; interacted objects (\textbf{L3}) and static fixtures (\textbf{L4}) are fitted to multi-view contact geometry with object motion driven by gripper-state rules (approach, grasp, hold, release) rather than noisy visual tracking; and after a 5-episode human pilot check, all episodes are replayed and rendered in parallel on GPU nodes (MuJoCo EGL / Isaac Sim). Every episode passes four automated gates---three-view SAM2 silhouette alignment for arms and objects, grasp-contact gap and penetration bounds, and neutral-color verification---with systematic pilot failures triggering rule revision before batch execution (thresholds and stored artifacts in \Cref{app:whitebox-data}).

\textbf{Production cost by granularity.} Because parallel batch rendering runs near real time, cost is dominated by one-off per-task agent modeling and scales monotonically with geometric detail: L1 requires zero modeling, L2 amortizes a single embodiment alignment across tasks, L3 adds object reconstruction and grasp rules, and L4 adds static scene layout (median per-task token costs in \Cref{app:whitebox-data}).

\subsection{Camera-Revisit Memory Data}
\label{sec:revisit-data}

\begin{figure}[!t]
  \centering
  \safegraphic[width=\linewidth]{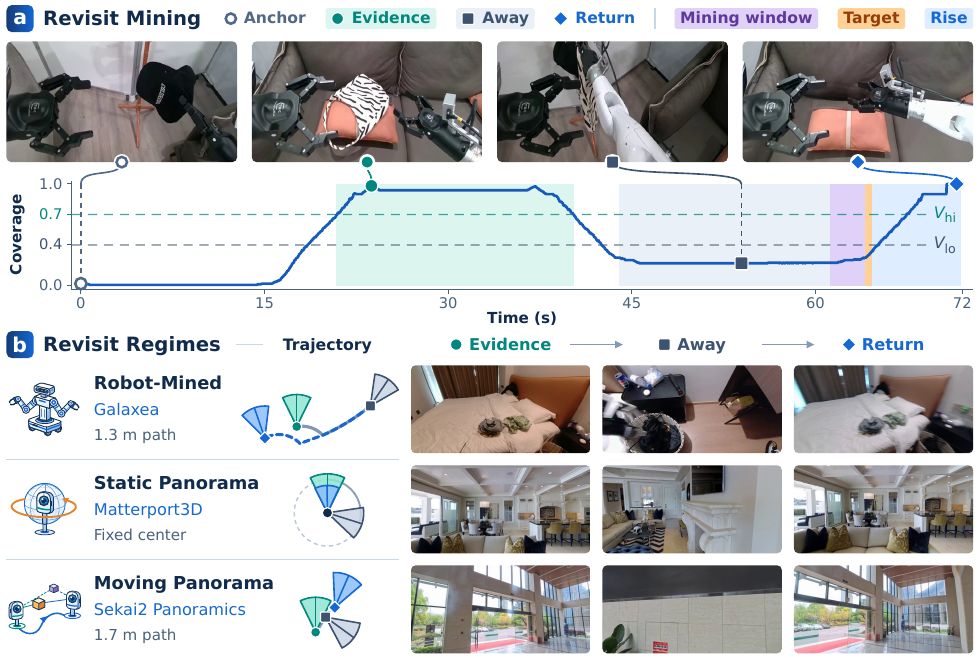}{0.36\textheight}
  \caption{\textbf{Camera-revisit memory data construction.} (a)~Visibility-based mining detects high--low--high revisit events from view coverage of the return frame (AgiBotWorld2025 example), requiring low overlap with the initial frame, an away interval longer than the 68-frame recent context window, and strong earlier overlap before the 17-frame target chunk (formal definition and thresholds in \Cref{app:revisit-data}). (b)~Complementary revisit regimes pair natural mobile robot trajectories (Galaxea) with fixed-center rotations (Matterport3D) and walking-parallax panoramas (Sekai2), each shown alongside its 2D top-down camera trajectory and viewing frustums. 
  \label{fig:revisit-data}}
\end{figure}

Most manipulation trajectories keep the camera nearly static, so landmarks rarely leave the recent context window and reappear. To supervise long-range view memory, we construct a $\sim$584-hour camera-revisit corpus ($\sim$71k clips) combining natural revisits mined from four robot datasets with controlled revisits synthesized from two panoramic sources (\Cref{fig:revisit-data}; per-source statistics in \Cref{app:revisit-data}). Clips are identified purely from camera geometry without object-identity labels, allowing one unified criterion across real, simulated, and synthetic footage.

\textbf{Geometry-based revisit criterion.} Using calibrated camera poses and frustum projection at reference depths $\{1,2\}\,\mathrm{m}$, we measure the fraction of a candidate return frame visible at every other frame (\Cref{fig:revisit-data}a). A clip qualifies as a revisit event when three conditions hold: (i)~\emph{low anchor overlap} with the initial frame so the returning view cannot be copied from frame~0; (ii)~an \emph{away interval} lasting longer than the 68-frame recent context window (\Cref{sec:memory}) so the region is evicted from short-term history; and (iii)~\emph{distant evidence} prior to departure with high overlap to the return frame. For each event, we score its memory-dependent fraction $M_{\mathrm{evt}}$---the conservative share of returning interior view points observed in distant evidence but absent from both the first-frame anchor and recent causal context---and deduplicate overlapping events to keep the earliest high-$M_{\mathrm{evt}}$ return (formal definition in \Cref{eq:mevt} and thresholds in \Cref{app:revisit-data}).

\textbf{Natural robot mining and panoramic synthesis.} Mining four robot datasets---BEHAVIOR-1K \citep{li2024behavior1k}, Galaxea \citep{jiang2025galaxea}, AgiBotWorld2025 \citep{bu2025agibot}, and ManipArena \citep{sun2026maniparena}---yields $\sim$51k clips ($\sim$420\,h) with synchronized actions, real object interaction, and both rotational and translational departures. To add clean large-angle turns and multi-meter parallax, we synthesize $\sim$20k clips ($\sim$160\,h) under the same revisit structure from two $360^\circ$ panoramic sources: fixed-center rotations in Matterport3D \citep{chang2017matterport3d} ($\sim$17.5k clips) and walking-parallax paths in Sekai2 Panoramics \citep{he2026sekai2} ($\sim$2.3k clips). Across sources, median $M_{\mathrm{evt}}$ confirms that most returning content must be recalled from long-term memory (\Cref{tab:revisit-sources}) and forms the candidate corpus supervising frustum-based retrieval during Stage~4 fine-tuning (\Cref{sec:memory,sec:training}).

\subsection{Failure and Exploration Data}
\label{sec:failure-data}

Teleoperation datasets consist almost exclusively of successful demonstrations along narrow task corridors. Models trained only on such footage exhibit a \emph{success bias}---hallucinating clean grasps or stable placements when a policy slips or releases off-center---and poor \emph{off-manifold controllability} in free space. For faithful closed-loop policy evaluation (\Cref{sec:exp-policyeval}), we construct a $\sim$135-hour simulated corpus ($\sim$42k episodes across 45 randomized bimanual tasks, 10 embodiments, and 25 indoor rooms; breakdowns and taxonomy in \Cref{fig:failure-data}, \Cref{app:failure-data}).

The corpus covers three complementary regimes: (i)~\emph{terminal failures} ($\sim$63\,h, $\sim$21k episodes) supervising broken contact physics across missed grasps, slips, placement and mid-air drops, workspace boundary topples, and scripted grip loosening; (ii)~\emph{perturbed execution and recovery} ($\sim$44\,h, $\sim$13k episodes) capturing hesitation, trajectory noise, detours, and miss-then-regrasp recovery; and (iii)~\emph{free-space exploration} ($\sim$27\,h, $\sim$8.5k episodes) executing contact-free sweeps and random empty-hand $\mathrm{SO}(3)$ waypoints. Geometry-locked photorealistic three-view re-rendering and text-guided appearance augmentation (\Cref{fig:failure-data}d) bridge visual appearance without altering contact geometry; paired with action-decoupled static captions (\Cref{sec:data-processing}), these data suppress success hallucination during policy evaluation.

\subsection{Processing, Filtering and Captioning}
\label{sec:data-processing}

\Cref{app:data-processing} details the four-stage pipeline, source counts, captioning rules, and prompt ablations.

\textbf{Camera and action canonicalization.} Each source selects one canonical head or egocentric camera with OpenCV camera-to-world extrinsics $\mathbf{T}_{\mathrm{env}\leftarrow\mathrm{cam}}(t)$ and intrinsics $\mathbf{K}_t$. Active end-effectors are transformed into the \emph{current} head-camera frame, $\mathbf{A}_t = \mathbf{T}_{\mathrm{env}\leftarrow\mathrm{cam}}(t)^{-1}\mathbf{T}_{\mathrm{env}\leftarrow\mathrm{eef}}(t)$, and converted into the unified 20-D adjacent-frame action vector defined in \Cref{eq:unified-action}, zero-padding unused arms alongside a binary validity mask. Deliberately omitting camera-motion compensation decouples manipulation from base and head motion, which enters separately via Camera PRoPE (\Cref{sec:camera}).

\textbf{Action-decoupled scene captioning.} A prompt such as \emph{place the three eggs next to a tree} can leak the intended outcome even when a grasp fails. We use \texttt{Qwen3-VL-8B-Instruct} \citep{bai2025qwen3vl} offline to describe the static layout and object attributes, retaining only consistent object identities from the original prompt. The auditor flags temporal narration, action verbs, contact, and viewpoint language for at most one repair pass. Caption coverage reaches $\sim$98--99\% with no blocking violations (\Cref{fig:data-processing,app:data-processing}).

\textbf{Quality filtering, windowing, and leakage-free splitting.} Upstream gates verify video decoding, cross-modal frame alignment, valid $\mathrm{SO}(3)$ poses, velocity bounds, and automated scene-cut boundaries that no training window may cross. Videos remain at native frame rates and are sliced along the H3 VAE's $17k{+}5$ frame cycle into 73-frame (Stage~1) and 158-frame (Stage~2) windows, with each window's RGB anchor and prompt embedding cached from its own first frame rather than episode frame~0. Accepted episodes are grouped by shared source videos into a 90\%/10\% Stage~1 split, and downstream fine-tuning excludes evaluation trajectories at the original-episode (and building or layout, where applicable) level across all derived views and renders (\Cref{app:data-processing}).

%% file: articles/05_model.tex
\section{Model}
\label{sec:model}

MoRA-World formulates hybrid neural simulation as conditional multi-view video generation. Given conditioning $\mathcal{C}^{(n)}$, the model predicts the next $T$ RGB frames across $V\in\{1,3\}$ synchronized camera views---generating a 17-frame (5-latent) chunk during causal streaming, or a clip of up to 158 frames during bidirectional synthesis:
\begin{equation}
  \mathbf{x}^{(n)}_{1:V} \sim p_\theta\!\left(\,\cdot \;\middle|\; \mathcal{C}^{(n)}\right),
  \qquad
  \mathcal{C}^{(n)} \triangleq \Big(\mathbf{x}^{(0)}_{1:V},\; \mathcal{H}^{(n)},\; \mathcal{M}^{(n)},\; \mathbf{r}^{(n)},\; \mathbf{a}^{(n)},\; \{\mathbf{T}^{(n)}_{v},\mathbf{K}^{(n)}_{v}\}_{v=1}^{V},\; c \Big),
  \label{eq:wm}
\end{equation}
Both modes share the first-frame RGB anchor $\mathbf{x}^{(0)}_{1:V}$, per-view camera poses and intrinsics $\{\mathbf{T}^{(n)}_{v},\mathbf{K}^{(n)}_{v}\}_{v=1}^{V}$, an action-decoupled scene caption $c$, and unified 20-D camera-frame bimanual actions $\mathbf{a}^{(n)}\in\mathbb{R}^{T\times20}$. Structural guidance $\mathbf{r}^{(n)}$ specifies scene motion and geometry. Bidirectional synthesis accepts L1 gripper traces or L2--L4 white-box renders. Single-view VR streaming uses L1 gripper traces generated on the fly, whereas three-view streaming accepts synchronized white-box renders. Both modes condition on a bounded history $\mathcal{H}^{(n)}$ and up to five retrieved views $\mathcal{M}^{(n)}$ (\Cref{fig:system}).

\paperfigure[0.24\textheight]{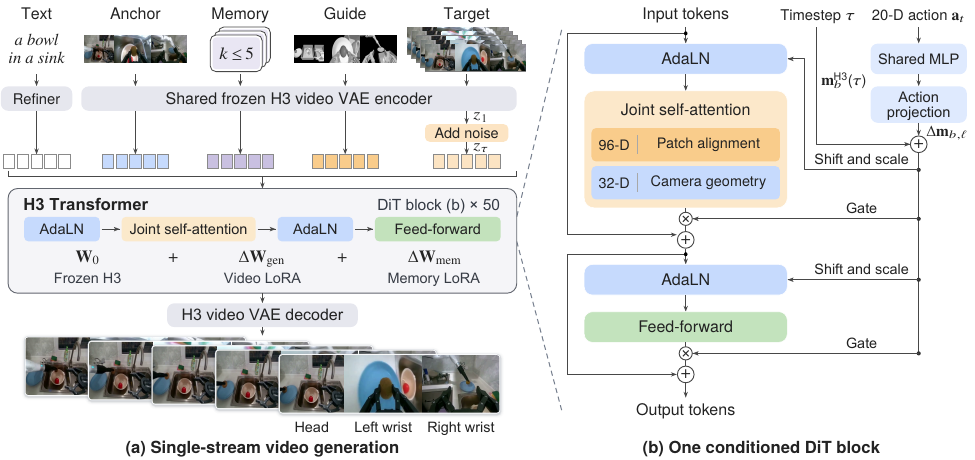}{\textbf{MoRA-World architecture.} (a)~H3 generates \href{https://morphi-ai.github.io/world-engine/assets-control/media/d01-5s/multi-scene-generated.mp4}{synchronized head and wrist views} from a single token sequence. Bidirectional training, causal AR adaptation, and distillation with SGF and DMD share the H3 backbone with stage-specific attention masks (\Cref{fig:attention-masks}). (b)~Each DiT block adds action offsets to the AdaLN timestep modulation for video tokens with valid action transitions. In each attention head, 3D MM-RoPE aligns guidance and target patches (96 dimensions) and Camera PRoPE encodes relative camera geometry (32 dimensions).\label{fig:system}}

\subsection{Backbone}
MoRA-World builds on MiniMax H3 \citep{minimax2026h3}, a frozen 33B-parameter, 50-layer multimodal video diffusion transformer paired with a two-layer text token refiner (\Cref{tab:arch}, \Cref{app:impl}). A frozen causal video VAE compresses RGB frames $16\times$ spatially into 24-channel latents ($2\times2$ patchified) and applies a repeating $(1,4,4,4,4)$ temporal grouping mapping every 17 RGB frames to 5 latent frames ($17n+5$ RGB $\leftrightarrow 5n+2$ latents). At 24\,fps, one 5-latent chunk spans 17 frames ($\approx 0.71$\,s), and a 20-latent sliding window covers 68 frames ($\approx 2.83$\,s).

We train under rectified flow matching \citep{lipman2023flow}. Given clean target latents $\mathbf{z}_1$, noise $\bm{\epsilon}\sim\mathcal{N}(\mathbf{0},\mathbf{I})$, and conditioning $\mathcal{C}$ from \Cref{eq:wm}, the interpolated latent and velocity-matching objective are
\begin{equation}
\begin{aligned}
  \mathbf{z}_{\tau} &= \tau\mathbf{z}_1 + (1-\tau)\bm{\epsilon}, \\
  \mathcal{L}_{\mathrm{FM}} &= \mathbb{E}_{\mathbf{z}_1,\bm{\epsilon},\tau}\!\left[\left\|v_\theta(\mathbf{z}_{\tau},\tau;\mathcal{C}) - (\mathbf{z}_1 - \bm{\epsilon})\right\|_2^2\right],
\end{aligned}
\label{eq:flow}
\end{equation}
with a shifted flow schedule $s=12$, where $\tau=1$ is clean and $\tau=0$ is pure noise (exact schedule and silent-audio handling in \Cref{app:impl}).

For each attention or FFN projection, we freeze the H3 weight matrix $\mathbf{W}_0$ and learn a rank-$384$ update $\Delta\mathbf{W}_{\mathrm{gen}}$ for video generation via low-rank adaptation (LoRA, $\alpha=384$). These updates and Action AdaLN account for $2.59$B trainable parameters. Stage~4 learns a separate rank-$384$ update $\Delta\mathbf{W}_{\mathrm{mem}}$ for view memory, with zero-initialized up-projections.

\subsection{Unified Cross-Embodiment Action Space}
\label{sec:action}
Robot platforms differ widely in joint count and kinematic chains, whereas 3D end-effector motion in the head-camera frame provides an embodiment-invariant interface directly coupled to visual motion. For each effector $e\in\{L,R\}$, we define a 10-D frame-to-frame action
\begin{equation}
  \mathbf{a}^{(e)}_t = \big[\,\Delta x,\ \Delta y,\ \Delta z,\ r_1,\ldots,r_6,\ g_{t+1}\,\big] \in \mathbb{R}^{10},
  \qquad
  \mathbf{a}_t = \big[\,\mathbf{a}^{(L)}_t\,;\,\mathbf{a}^{(R)}_t\,\big] \in \mathbb{R}^{20},
  \label{eq:unified-action}
\end{equation}
consisting of relative camera-frame translation $\Delta\mathbf{p}_t=\mathbf{p}_{t+1}-\mathbf{p}_t$ (standardized to unit scale, \Cref{app:data-processing}), continuous 6-D relative rotation from the first two columns of $\Delta\mathbf{R}_t=\mathbf{R}_{t+1}\mathbf{R}_t^\top$, and next-frame gripper openness $g_{t+1}\in[0,1]$ ($0$ closed, $1$ open). Human hands map to the same 20-D interface, while unused arm channels are zero-padded for single-arm robots and inactive effectors.

To align per-frame actions with H3's $(1,4,4,4,4)$ latent cadence, we group up to four consecutive transitions per latent frame and encode each group through a shared two-layer SiLU MLP into $\mathbf{h}_{a,\ell}\in\mathbb{R}^{D}$. Every transformer block $b\in\{1,\ldots,50\}$ adds six-way adaptive layer normalization (AdaLN) \citep{peebles2023dit} offsets via an independent rank-$256$ bottleneck:
\begin{equation}
\begin{aligned}
  \Delta\mathbf{m}_{b,\ell} &= v_\ell\,\mathbf{U}_b\mathbf{B}_b\operatorname{SiLU}(\mathbf{h}_{a,\ell}),
  \qquad \mathbf{B}_b\in\mathbb{R}^{256\times D},\quad \mathbf{U}_b\in\mathbb{R}^{6D\times256}, \\
  \mathbf{m}_{b,\ell} &= \mathbf{m}_{b}^{\mathrm{H3}}(\tau) + \Delta\mathbf{m}_{b,\ell},
\end{aligned}
\label{eq:action-adaln}
\end{equation}
Here $\mathbf{m}_{b}^{\mathrm{H3}}(\tau)$ denotes H3's timestep modulation. The mask $v_\ell$ disables action conditioning wherever no valid transition exists, including the first latent frame ($v_0=0$) and camera-only clips. We apply the offsets only to target video tokens and initialize $\mathbf{U}_b$ to zero, so the adapter initially leaves H3's output unchanged (\Cref{app:impl}).

Camera PRoPE encodes camera motion (\Cref{sec:camera}), whereas Action AdaLN encodes effector motion relative to the camera. For example, the model can follow a mobile robot across a room and then guide its arms through a manipulation task. We use the same weights for single-arm and dual-arm robots, mobile manipulators, and human hands (\Cref{fig:embodiments}).

\paperfigure[0.21\textheight]{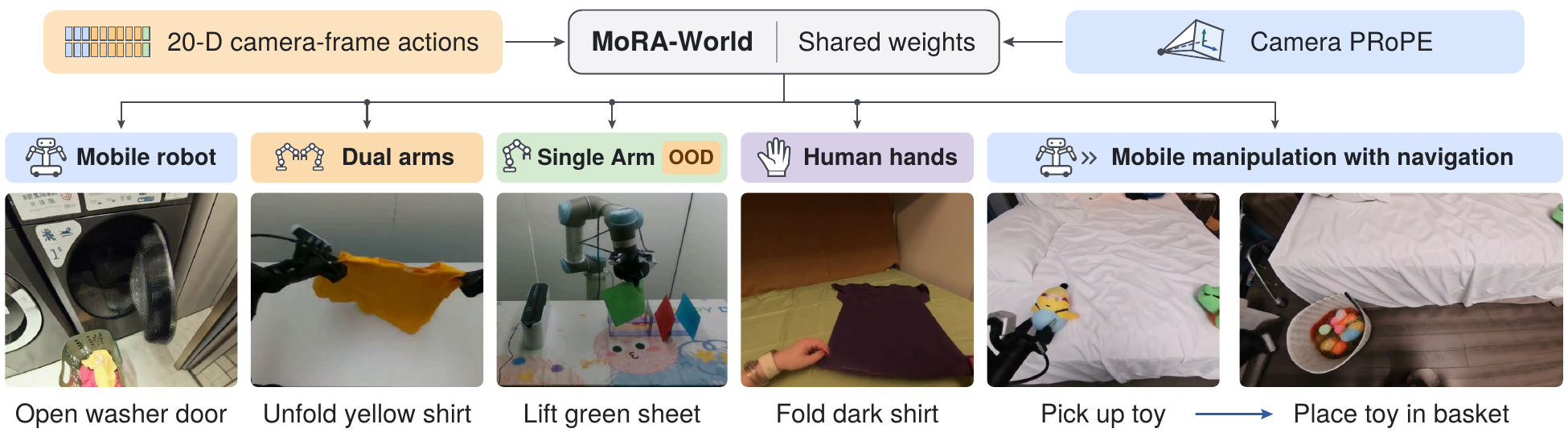}{\textbf{Cross-embodiment generation.} With the same weights, a unified 20-D camera-frame action space, and Camera PRoPE, MoRA-World generates videos of a mobile robot opening a washing machine, a dual-arm robot unfolding a yellow shirt, a previously unseen single-arm robot lifting a green sheet, human hands folding a dark shirt, and a mobile manipulator carrying a toy to a basket.\label{fig:embodiments}}

\subsection{Multi-Granularity Structural Guidance}
\label{sec:whitebox}
We represent structural guidance at four levels of detail (\Cref{sec:structural-guidance-data}, \Cref{fig:data}d). L1 traces the grippers in the head-camera view. Synchronized white-box renders add the robot arms at L2, manipulated objects at L3, and static fixtures at L4. The guidance specifies motion and geometry, while the first-frame RGB anchor supplies materials and lighting. Changing the anchor lets us render the same physics-verified trajectory with different appearances.

We encode the guidance video and the RGB target with the same frozen H3 VAE and $2\times2$ patch projection (\Cref{fig:system}). A 158-frame clip yields 47 latent frames. We pair each target latent frame with its corresponding guidance frame and pack the tokens into a single sequence
\begin{equation}
  \mathbf{H} = \big[\,\mathbf{H}_{c}\;;\;\mathbf{H}_{\mathrm{anchor}}\;;\;\mathbf{H}_{\mathrm{mem}}\;;\;\mathbf{H}_{\mathrm{ref}}\;;\;\mathbf{H}_{\mathrm{audio}}\;;\;\mathbf{H}_{\mathrm{target}}(\tau)\,\big],
  \label{eq:joint-sequence}
\end{equation}
where $\mathbf{H}_c$ contains the text tokens. During streaming, $\mathbf{H}_{\mathrm{mem}}$ contains retrieved views (\Cref{sec:memory}), and the attention cache stores the recent history $\mathcal{H}^{(n)}$. We assign clean visual conditions a fixed timestep $\tau_{\mathrm{cond}}=0.999$ and target tokens the current flow timestep $\tau$.

We align each guidance patch with its target using \textbf{3D MM-RoPE} \citep{su2024roformer}. The two patches occupy different positions in the sequence but share the same latent time $\ell$ and spatial coordinates $(y,x)$,
\begin{equation}
  \mathbf{p}_{\mathrm{ref}}(\ell,y,x) = \mathbf{p}_{\mathrm{target}}(\ell,y,x) = (\ell,y,x).
  \label{eq:rope-align}
\end{equation}
Camera PRoPE encodes per-view geometry (\Cref{sec:camera}). Target queries attend jointly to the aligned guidance, RGB anchor, text, visible video tokens, and any retrieved views. The same layout supports either a single $480\times832$ view (390 patches per latent frame) or a $576\times640$ head view paired with two $288\times384$ wrist views (576 active patches per latent frame, \Cref{fig:whitebox-packing,app:impl}).

\paperfigure[0.21\textheight]{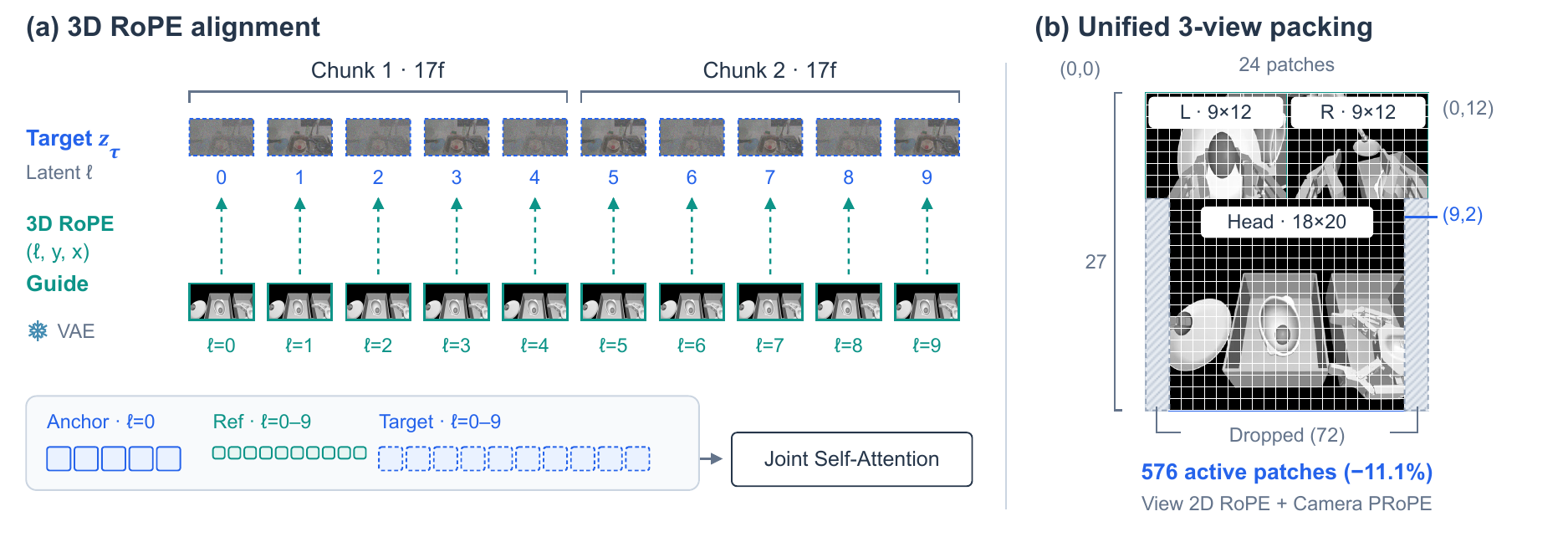}{\textbf{Structural guidance and three-view packing.} (a)~Each guidance patch shares its 3D RoPE coordinates with the corresponding target patch. (b)~Synchronized head ($18\times20$) and dual-wrist ($9\times12$) views pack onto a T-shaped $27\times24$ virtual canvas, dropping 72 unused corner patches to yield 576 active patches ($-11.1\%$) with view-specific 2D RoPE and Camera PRoPE.\label{fig:whitebox-packing}}

\subsection{Camera-Aware Attention}
\label{sec:camera}
An object can move across the image because the camera moves, the gripper moves, or both. To relate head and wrist views as the robot moves, we encode camera geometry directly in self-attention with \textbf{Camera PRoPE} \citep{li2025prope}.

Each 128-D attention head allocates 96 dimensions to H3's native 3D MM-RoPE and 32 to Camera PRoPE. We divide the latter into eight 4-D homogeneous projective blocks with no learnable parameters. Expressing extrinsics $\mathbf{T}^{\mathrm{c2w}}_{v,\ell}\in\mathrm{SE}(3)$ relative to the initial head camera $\mathbf{T}^{\mathrm{c2w}}_{\mathrm{head},0}$ and combining them with normalized intrinsics $\mathbf{K}_{v,\ell}\in\mathbb{R}^{3\times 3}$, we define
\begin{equation}
\begin{aligned}
  \mathbf{V}_{v,\ell} &= \big(\mathbf{T}^{\mathrm{c2w}}_{v,\ell}\big)^{-1}\mathbf{T}^{\mathrm{c2w}}_{\mathrm{head},0} = \begin{bmatrix}\mathbf{R}_{v,\ell} & \mathbf{t}_{v,\ell} \\ \mathbf{0}^\top & 1\end{bmatrix}, \\
  \tilde{\mathbf{t}}_{v,\ell} &= \frac{\ln(1+\|\mathbf{t}_{v,\ell}\|_2)}{4\|\mathbf{t}_{v,\ell}\|_2}\,\mathbf{t}_{v,\ell},
  \qquad
  \mathbf{P}_i = \operatorname{diag}(\mathbf{K}_{v(i),\ell(i)}, 1)\,\tilde{\mathbf{V}}_{v(i),\ell(i)} \in \mathbb{R}^{4\times 4},
\end{aligned}
\label{eq:camera-projective}
\end{equation}
where token $i$ belongs to view $v(i)$ at latent frame $\ell(i)$, and logarithmic damping $\tilde{\mathbf{t}}_{v,\ell}$ (with $\tilde{\mathbf{t}}=\mathbf{0}$ at $\mathbf{t}=\mathbf{0}$) keeps projective magnitudes well conditioned across multi-meter mobile navigation. Within the 32-D suffix, each 4-D block $\mathbf{q}_i,\mathbf{k}_j,\mathbf{v}_j\in\mathbb{R}^4$ transforms through $\mathbf{P}_i$:
\begin{equation}
\begin{aligned}
  \hat{\mathbf{q}}_i &= \mathbf{P}_i^\top \mathbf{q}_i, \qquad \hat{\mathbf{k}}_j = \mathbf{P}_j^{-1}\mathbf{k}_j, \qquad \hat{\mathbf{v}}_j = \mathbf{P}_j^{-1}\mathbf{v}_j, \\
  \hat{\mathbf{q}}_i^\top \hat{\mathbf{k}}_j &= \mathbf{q}_i^\top \big(\mathbf{P}_i \mathbf{P}_j^{-1}\big)\mathbf{k}_j,
  \qquad
  \mathbf{o}_i^{\mathrm{cam}} = \mathbf{P}_i \sum_j a_{ij}\hat{\mathbf{v}}_j = \sum_j a_{ij}\big(\mathbf{P}_i \mathbf{P}_j^{-1}\big)\mathbf{v}_j,
\end{aligned}
\label{eq:camera-attention}
\end{equation}
where $a_{ij}$ is the full-head attention weight. Both scores and aggregated values in the camera subspace depend exclusively on the damped relative projective transform $\mathbf{P}_i\mathbf{P}_j^{-1}$, while non-visual tokens receive $\mathbf{P}_i=\mathbf{I}_4$.

\subsection{Frustum-Coverage View Memory}
\label{sec:memory}
During streaming, attention retains the first five latent frames as a permanent sink and the most recent 20 latent frames (68 RGB frames) in a sliding window. Because this window may no longer cover a previously visited region when the camera returns, we archive each evicted latent frame with its camera pose and intrinsics as $(\mathbf{z}_i,\mathbf{T}_i,\mathbf{K}_i)$.

Before generating chunk $n$, the retriever queries archived views against three head-camera poses spanning the upcoming chunk (start, midpoint, end). Measuring asymmetric frustum overlap $\operatorname{ov}(q,i)\in[0,1]$ over a volume-uniform 3D grid in $[0.1, 5.0]$\,m, it greedily selects up to $k=5$ complementary views $\mathcal{M}^{(n)}$ maximizing
\begin{equation}
  s(i\mid\mathcal{S}) = \Delta\operatorname{Cov}(i\mid\mathcal{S}) + \lambda_{\mathrm{ov}}\,\overline{\operatorname{ov}}(i) - \lambda_d\,\tilde{d}_i - \lambda_{\mathrm{red}}\,\operatorname{Red}(i,\mathcal{S}) + \lambda_t\,e^{-\Delta t_i/\tau_t},
  \label{eq:memory-retrieval}
\end{equation}
balancing marginal coverage gain $\Delta\operatorname{Cov}(i\mid\mathcal{S})$, mean query overlap $\overline{\operatorname{ov}}(i)$, normalized camera distance $\tilde{d}_i$, pairwise redundancy $\operatorname{Red}(i,\mathcal{S})$, and exponential recency over elapsed time $\Delta t_i$ (discretization, exact terms, and weights in \Cref{app:impl}).

We insert retrieved latents immediately after the first-frame anchor in \Cref{eq:joint-sequence}. We preserve each view's spatial coordinates and camera geometry. All retrieved views share the temporal RoPE index $\ell_{\mathrm{mem}}=-1$, so their positional distance from the current chunk is independent of age. We train a separate rank-$384$ Memory LoRA using selected trajectories from our camera-revisit corpus (\Cref{sec:revisit-data}), supplemented with ordinary interaction and startup sequences (\Cref{app:impl}). \Cref{fig:memory} illustrates a shoe-cabinet revisit where the model jointly attends to retrieved latents from earlier generated views and recent latents. \Cref{sec:exp-compare} evaluates consistency across revisits.

\paperfigure[0.24\textheight]{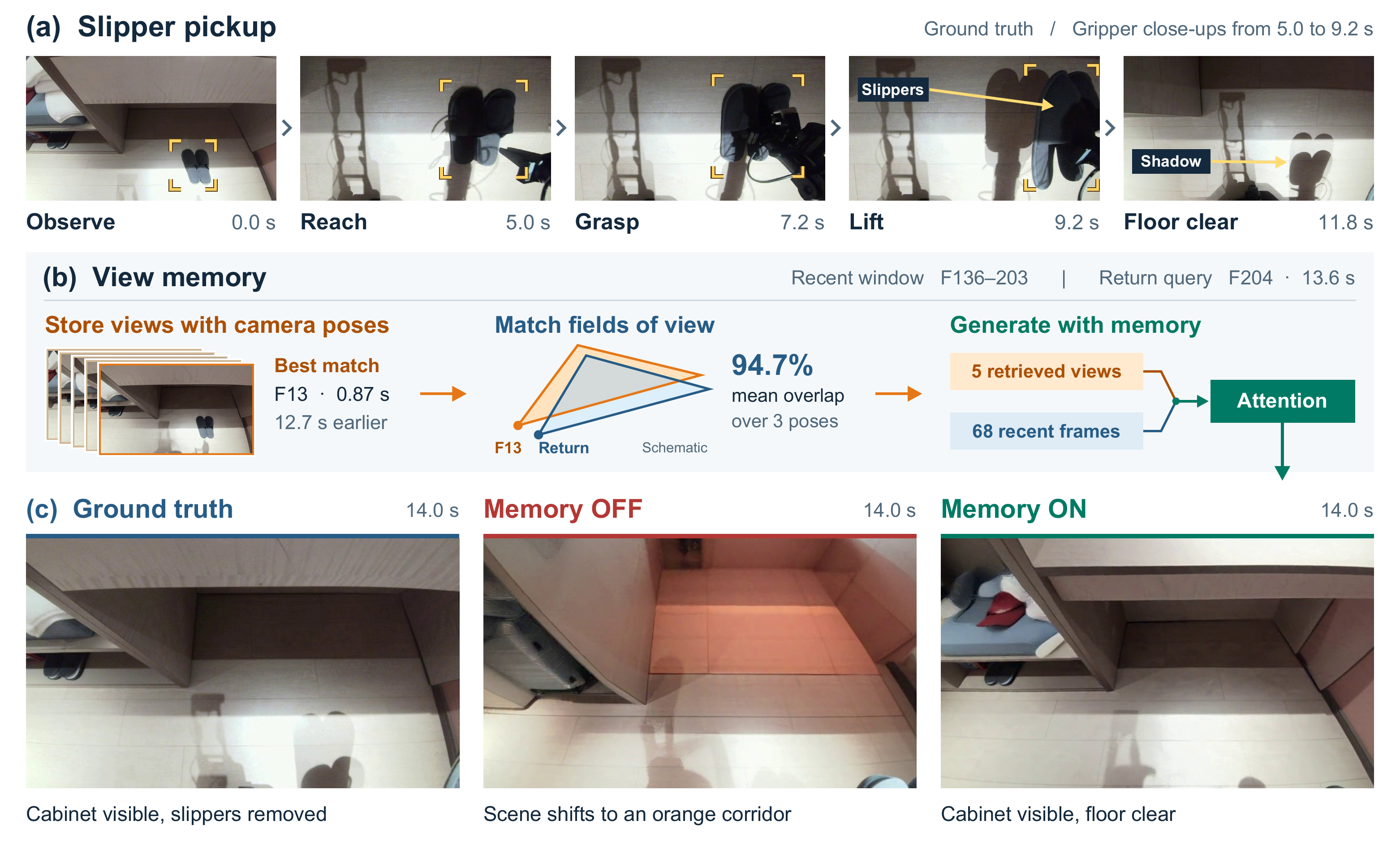}{\textbf{Frustum-coverage view memory on a shoe-cabinet revisit.} (a)~Ground-truth footage shows the robot reaching for, grasping, and lifting slippers from the floor by a shoe cabinet. (b)~After a 153-frame observed prefix with its first chunk permanently cached, generation starts at F0. At F204 (13.6\,s), retrieval selects five earlier generated views, led by F13 (12.7\,s earlier) with 94.7\% mean frustum overlap across three query poses. (c)~At 14.0\,s, memory off yields an orange corridor, whereas memory on shows the cabinet with no slippers on the floor, consistent with ground truth.\label{fig:memory}}

\subsection{Training Recipe}
\label{sec:training}
All five stages share the frozen 33B H3 backbone, action representation, and Camera PRoPE. After bidirectional pretraining (Stage 1), training branches into multi-view synthesis (Stage 2) and causal streaming (Stage 3). The causal model serves as the foundation for two independent extensions: view-memory adaptation (Stage 4) and four-step distillation (Stage 5), with the frozen Stage 1 model serving as the distillation teacher.

\textbf{Stage 1: Bidirectional pretraining.} We jointly optimize $\Delta\mathbf{W}_{\mathrm{gen}}$ and the action adapter on the 5,175-hour corpus (\Cref{sec:data}) using 73-frame windows conditioned on 20-D actions, cameras, and L1 gripper traces.

\textbf{Stage 2: Bidirectional multi-view fine-tuning.} We extend the context to 158 frames and train on single views and synchronized head and wrist views. We mix L2--L4 white-box renders and L1 traces in an $80{:}20$ ratio. The resulting bidirectional model renders multi-view videos and synthesizes OMP trajectories (\Cref{sec:omp}).

\textbf{Stage 3: Causal autoregressive adaptation.} Starting from Stage~1, we train with \textbf{dual-stream parallel teacher forcing} over 158-frame windows partitioned into nine 17-frame chunks and a final five-frame chunk. In the clean stream, $C_i$ attends to $C_{\leq i}$. In the noisy stream, $N_i$ attends to itself and up to five preceding clean chunks. We sample a separate flow timestep for each noisy chunk, restrict guidance to the current and preceding chunks, and prevent prefix tokens from attending to video tokens (\Cref{fig:attention-masks}).

\textbf{Stage 4: View-memory fine-tuning.}
We freeze the Stage~3 causal model and train only the rank-$384$ Memory LoRA $\Delta\mathbf{W}_{\mathrm{mem}}$. For each target chunk, we construct the local history and retrieval archive from the preceding ground-truth trajectory. Each forward pass processes up to five history chunks and one target chunk (102 frames in total), with additional memory views retrieved from earlier observations outside this context. Training proceeds in two rounds, first supervising individual target chunks and then three consecutive targets with separately constructed histories (\Cref{app:impl}).

\begin{samepage}
\textbf{Stage 5: Few-step self-rollout distillation.} We initialize the student from Stage~3 and use a frozen bidirectional teacher to reduce the sampling budget from about 30 steps per chunk to four. Following \citet{duan2026echo}, we combine \textbf{Self-Gradient Forcing (SGF)} \citep{zhuang2026sgf} with \textbf{Distribution Matching Distillation (DMD)} \citep{yin2024dmd}. Each training rollout uses two passes.\par
\end{samepage}
\begin{itemize}
  \item \textbf{Autoregressive rollout.} The student generates a sequence from its own history with gradients disabled (\Cref{alg:inference}). We record the noisy inputs at a randomly selected exit step $\tau_e$ and the resulting clean latents.
  \item \textbf{Parallel reconstruction.} The student reconstructs all chunks in one forward pass under the Stage~3 mask. We detach the recorded clean latents but propagate gradients through the computation of their keys and values. Losses on later chunks thus train the student to write the history it will use for future predictions.
\end{itemize}
\begin{samepage}
We re-noise the Pass~2 reconstructed latents $\hat{\mathbf{z}}_1$ to $\hat{\mathbf{z}}_\tau$. The frozen teacher predicts $\hat{\mathbf{z}}_1^{\mathrm{real}}$, an online critic predicts $\hat{\mathbf{z}}_1^{\mathrm{fake}}$, and we update the student along
\begin{equation}
  \nabla_\theta \mathcal{L}_{\mathrm{DMD}} = \mathbb{E}_{\tau}\!\left[\frac{\hat{\mathbf{z}}_1^{\mathrm{fake}}(\hat{\mathbf{z}}_\tau, \tau) - \hat{\mathbf{z}}_1^{\mathrm{real}}(\hat{\mathbf{z}}_\tau, \tau)}{\operatorname{sg}\!\big(\operatorname{mean}\big|\hat{\mathbf{z}}_1 - \hat{\mathbf{z}}_1^{\mathrm{real}}(\hat{\mathbf{z}}_\tau, \tau)\big|\big)}\,\frac{\partial \hat{\mathbf{z}}_1}{\partial \theta}\right],
  \label{eq:dmd}
\end{equation}
where $\operatorname{sg}(\cdot)$ stops gradients through the scalar normalizer. For real-time evaluation (\Cref{sec:realtime,sec:exp-distill}), we use the dual-expert \textbf{SGF} variant, in which a dedicated trainable adapter writes the history with the frozen backbone. At inference, we can attach the Stage~4 Memory LoRA to both experts to recover earlier views during long rollouts.
\end{samepage}

%% file: articles/06_realtime.tex
\begingroup
\setlength{\parskip}{0.40em}
\titlespacing*{\section}{0pt}{1.15em}{0.45em}
\begin{figure}[!t]
  \centering
  \includegraphics[width=\linewidth]{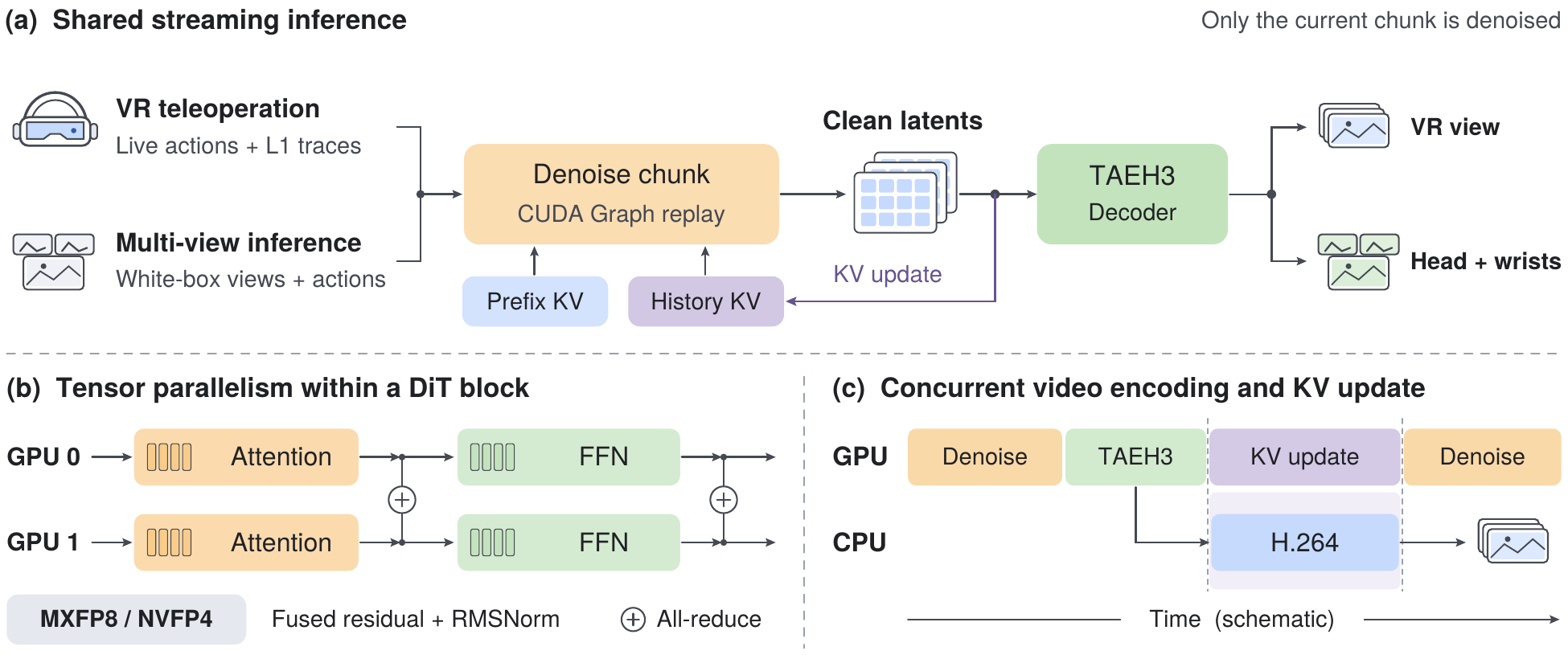}
  \caption{\textbf{Shared acceleration for VR teleoperation and white-box-conditioned multi-view inference.}
  \textbf{a}, Clean latents feed both the decoder and the history update.
  \textbf{b}, Tensor parallelism splits attention heads and feed-forward channels across two GPUs.
  \textbf{c}, H.264 encoding overlaps with the cache update (schematic timing).%
  \label{fig:realtime-accel}}
\end{figure}

\section{Streaming Inference and Real-Time Serving}
\label{sec:realtime}

On two NVIDIA Blackwell GPUs, the four-step SGF student renders a single $480\times832$ view at \textbf{67.0\,FPS} in VR replay. Given white-box renders and actions, the DMD student generates three synchronized views in one $576\times1024$ frame at a median of \textbf{48.23\,FPS}, using four steps for the first chunk and three thereafter.

\setlength{\intextsep}{6pt plus 1pt minus 1pt}
\titlespacing*{\subsection}{0pt}{0.80em}{0.3em}
\setlength{\floatsep}{9pt plus 2pt minus 2pt}
\setlength{\textfloatsep}{10pt plus 2pt minus 3pt}
\subsection{Shared Streaming Architecture}
\label{sec:inference-loop}
\label{sec:serving}

In both modes, we cache the keys and values for fixed inputs and recent chunks. Each denoising step therefore processes only the current chunk (\Cref{fig:realtime-accel}). We split attention heads and feed-forward channels across two GPUs and use CUDA Graphs to replay mixed-precision kernels.

As soon as denoising ends, we decode the clean latents with TAEH3, the lightweight decoder for MiniMax H3 from the \href{https://github.com/madebyollin/taehv}{TAEHV project}. The CPU can then start H.264 encoding while the GPUs use the same latents to update the cache for the next chunk.

\subsection{Real-Time VR Teleoperation}
\label{sec:runtime}

In controlled replay, TAEH3 \citep{boerbohan2026taeh3} halved the median cycle time to 253.7\,ms (\textbf{67.0\,FPS}). In a separate \textbf{45\,fps} live test, the estimated median controller-to-headset latency was 663\,ms (\Cref{tab:latency} and \Cref{fig:realtime}). For deployment, we use \textbf{24\,FPS} to match the frame rate of the training videos. Each 17-frame chunk then captures a longer segment of the operator's motion (0.71\,s versus 0.38\,s at 45\,fps).

\begin{table}[!t]
  \centering
  \small
  \caption{\textbf{VR inference on two Blackwell GPUs} ($480\times832$, 17 frames per chunk).\label{tab:latency}}
  \setlength{\tabcolsep}{4.5pt}
  \begin{minipage}[t]{0.57\linewidth}
    \centering
    \textbf{(a) Controlled replay} (720 chunks)\\[1pt]
    \begin{tabularx}{\linewidth}{>{\raggedright\arraybackslash}X r r r}
      \toprule
      Decoder & p50 (ms) & p95 (ms) & FPS \\
      \midrule
      TAEH3 & \textbf{253.7} & \textbf{255.3} & \textbf{67.0} \\
      H3 VAE (BF16) & 511.5 & 516.4 & 33.2 \\
      \bottomrule
    \end{tabularx}
  \end{minipage}\hfill
  \begin{minipage}[t]{0.40\linewidth}
    \centering
    \textbf{(b) Live VR test at 45\,fps} (961 chunks, MXFP8)\\[1pt]
    \begin{tabularx}{\linewidth}{>{\raggedright\arraybackslash}X r r}
      \toprule
      Path & p50 (ms) & p95 (ms) \\
      \midrule
      Server frame-send & 262 & 266 \\
      Controller $\rightarrow$ VR & 663 & 669 \\
      \bottomrule
    \end{tabularx}
  \end{minipage}
\end{table}

\begin{figure}[t]
  \centering
  \includegraphics[width=0.95\linewidth]{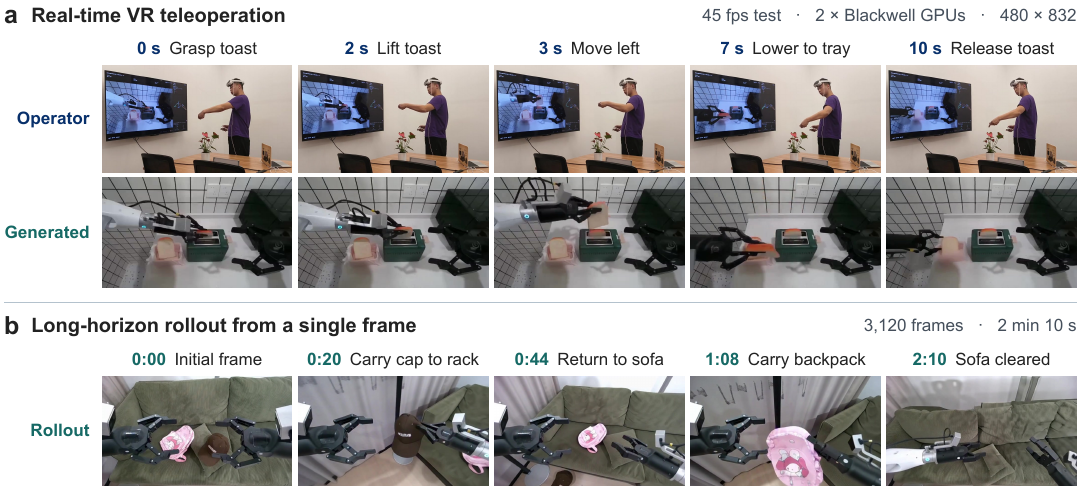}
  \caption{\textbf{Interactive and long-horizon rollouts.} (a)~Operator and generated views during the 45\,fps VR test. (b)~A 3,120-frame rollout from one initial image spans 2\,min 10\,s.\label{fig:realtime}}
\end{figure}

\subsection{White-Box-Conditioned Multi-View Inference}
\label{sec:multiview-streaming}

The DMD student generates synchronized head and wrist views from initial RGB images, white-box renders, and robot actions. Reducing denoising steps, history length, and retrieval depth increased median throughput from 27.79 to \textbf{48.23\,FPS} ($1.74\times$). All 50 accelerated runs exceeded 45\,FPS. Mean SSIM against the four-step DMD reference fell by 0.0071 (\Cref{tab:streaming-multiview}).

\begin{table}[t]
  \centering\small
  \caption{\textbf{Standard and accelerated three-view inference.} Each $576\times1024$ frame combines all three views. We count how often the next chunk finishes encoding within the time it takes to play the previous 17 frames at 45\,FPS (\Cref{app:serving}).\label{tab:streaming-multiview}}
  \setlength{\tabcolsep}{4pt}
  \begin{tabular*}{\linewidth}{@{\extracolsep{\fill}}lrrrr@{}}
    \toprule
    Sampler & Median FPS & Min. FPS & Intervals at $\geq 45$\,FPS & Mean SSIM \\
    \midrule
    Standard & 27.79 & 27.37 & 15/160 & 0.8941 \\
    Accelerated & \textbf{48.23} & \textbf{47.17} & \textbf{400/400} & 0.8869 \\
    \bottomrule
  \end{tabular*}
\end{table}

\endgroup

%% file: articles/07_omp.tex
\section{Demonstration Synthesis with OMP}
\label{sec:omp}
\begin{figure}[t]
  \centering
  \safegraphic[width=\linewidth]{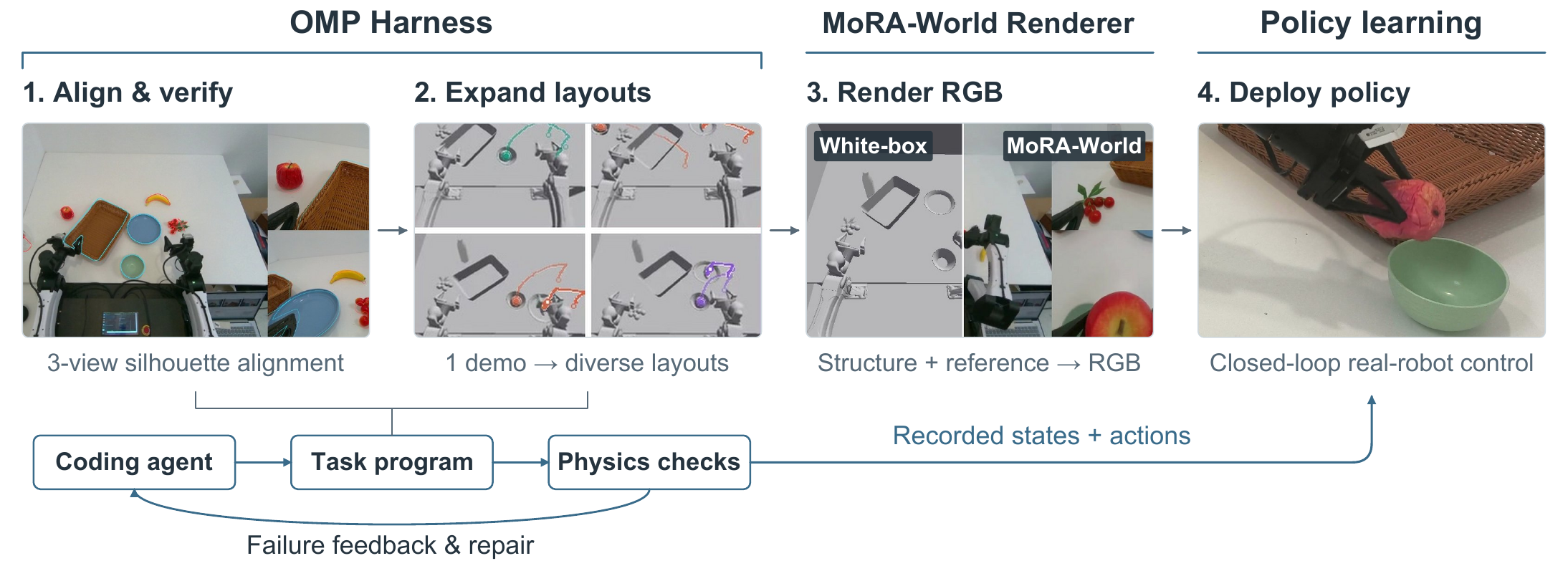}{0.30\textheight}
  \caption{\textbf{Demonstration synthesis for policy learning.} (1--2) The OMP Harness reconstructs the scene and executes a task program in sampled layouts. Failed executions provide feedback for program revision. (3) MoRA-World renders verified trajectories using the demonstration as an appearance reference. (4) The policy trains on the rendered views paired with simulated states and actions.\label{fig:omp}}
\end{figure}

We use \textbf{OMP} (One $\rightarrow$ Many $\rightarrow$ Photorealistic) to generate policy training data from a single real demonstration. For each sampled layout, OMP plans and verifies a new trajectory in simulation. MoRA-World then synthesizes three synchronized camera views of its execution (\Cref{fig:omp}). The same simulation supplies both the motion that conditions the renderer and the action targets used to train the policy.

\subsection{Scene Calibration and Task Representation}
\label{sec:omp-align}
\label{sec:omp-program}
We synchronize the overhead or head camera and both wrist cameras with the recorded robot state. Camera intrinsics, extrinsics, and robot kinematics define a common coordinate frame for reconstruction and motion planning. For fruit sorting, we estimate object poses and scales by minimizing the discrepancy between projected template silhouettes and observed masks across visible views (\Cref{eq:omp-sil}). We also inspect the geometry of contact surfaces, including container rims and drawer fronts, which silhouettes alone may constrain poorly.

A coding agent encodes the demonstrated sequence of contacts in a task program. The program specifies the role of each arm and computes motion targets relative to object geometry. For bottle placement, the bottle pose determines the grasp, while the tray pose and rim height determine the transport path and release point. For drawer closing, the cabinet pose and drawer opening jointly determine where the two arms brace and push.

\subsection{Layout Sampling and Physical Verification}
\label{sec:omp-layout}
We sample the scene variables in \Cref{tab:omp-tasks} subject to workspace boundaries, object clearance, camera visibility, and reachability. A pick-and-place layout must admit both a grasp and a placement with the assigned arm. A drawer layout must admit simultaneous contact by both arms. We typically target 50 candidate layouts that span the feasible positions and orientations while preserving the distribution of arm assignments.

For each layout, the program plans a collision-free approach and transport path and executes the contact sequence in PhysX. The simulator integrates dynamics at 4\,ms intervals under 50\,Hz joint commands. If execution fails, the planner adjusts geometric targets and retries. Persistent failures can trigger a bounded number of revisions to the task program. We retain a trajectory only if it satisfies the task completion and collision criteria in two independent executions from the same initial configuration, each in a freshly initialized scene.

\begin{table}[!t]
  \centering
  \small
  \caption{\textbf{Layout variation and manipulation constraints in OMP.} Each row specifies the scene variables that change across demonstrations and the interaction that must be preserved. Both platforms use two wrist cameras in addition to the overhead or head camera.\label{tab:omp-tasks}}
  \setlength{\tabcolsep}{5pt}
  \renewcommand{\arraystretch}{1.23}
  \begin{tabularx}{\linewidth}{@{}>{\raggedright\arraybackslash}p{2.65cm} >{\raggedright\arraybackslash}X >{\raggedright\arraybackslash}X@{}}
    \toprule
    \textbf{Task} & \textbf{Scene variables} & \textbf{Manipulation constraint} \\
    \midrule
    \multicolumn{3}{@{}l}{\textit{Tabletop manipulation on a dual-arm YAM robot with an overhead camera}} \\
    Fruit sorting & Positions and orientations of fruits and containers & Place each fruit in its assigned container. \\
    Bottle on tray & Bottle and tray positions, tray orientation & Carry the bottle over the tray rim and release it on the tray. \\
    Close drawer & Cabinet position and orientation, initial drawer opening & Brace the cabinet with one arm while the other closes the drawer. \\
    \midrule
    \multicolumn{3}{@{}l}{\textit{Mobile litter collection on a wheeled dual-arm robot with a head camera}} \\
    Non-empty bin & Robot, bin, and bottle positions & Deposit the bottle in a bin that already contains litter. \\
    Tipped bin & Bin pose and diameter, bottle position & Return the bin to an upright position before depositing the bottle. \\
    \bottomrule
  \end{tabularx}
\end{table}

\subsection{Multi-View Rendering and Temporal Alignment}
\label{sec:omp-render}
For each verified trajectory, we render the full simulated scene from the three calibrated cameras. These L4 structural videos specify the motion of the robot, the objects, and the cameras. MoRA-World conditions on these videos and the real reference images to generate synchronized RGB observations (\Cref{sec:model}).

The reference images depict the original layout, whereas the simulated trajectory starts in a sampled layout. To align the two, we prepend a 47-frame structural sequence that interpolates the object poses from the reference layout to the simulated initial state. We discard this prefix and any temporal padding after rendering. For a trajectory of length $T$, only the $T$ frames corresponding to simulated execution provide policy supervision. We check all three streams for missing or duplicated objects, inconsistent contacts, and temporal discontinuities.

\subsection{Policy Supervision and Recovery from Execution Failures}
\label{sec:omp-deploy}
For a simulated trajectory of length $T$, let $q_t$ and $u_t$ denote the measured robot state and commanded action at step $t$, and let $\hat I^{v}_{t}$ denote the corresponding rendered image in view $v$. After removing the initialization frames, the training sequence is
\[
  \mathcal{D} = \bigl\{(o_t,u_t)\bigr\}_{t=0}^{T-1}, \qquad o_t = (\hat I^{1}_{t},\hat I^{2}_{t},\hat I^{3}_{t},q_t).
\]
We align the three image streams by timestamp and sample action chunks within episode boundaries. At deployment, the policy takes camera images and proprioceptive measurements as input.

To generate corrective demonstrations, we reconstruct states encountered during unsuccessful real-robot rollouts using synchronized camera images and robot telemetry. The task program replans the remaining motion from each recovered state. Because the failure images already depict that state, we initialize the renderer with those images and repeat the initial structure in place of the layout transition.

For fruit sorting and bottle placement, we generate new layouts from one demonstration per task. For drawer closing, we also generate corrective trajectories from failed attempts. For mobile litter collection, we fine-tune a separate copy of the pretrained policy for each bin condition. \Cref{sec:exp-omp} reports real-robot performance, and \Cref{app:omp} gives the implementation details.

%% file: articles/08_experiments.tex
\section{Experiments}
\label{sec:experiments}

\begingroup
\setlength{\parskip}{0.85em}
\subsection{Experimental Setup}
We evaluate whether MoRA-World preserves the motion and appearance of recorded interactions, whether policies trained on its generated observations transfer to hardware, and whether simulated success rates track those measured on real robots. We assess the first question with video and camera metrics and the latter two with real-robot trials.

\textbf{Model configurations.}
Unless otherwise specified, we use the Stage~2 bidirectional model with 30 rectified flow steps and the full H3 VAE decoder (\Cref{sec:training,tab:stages}). Robot-conditioned video benchmarks use L2 robot geometry. OMP uses L4 scene geometry for training data synthesis, and mobile closed-loop evaluation uses L3 guidance (\Cref{sec:omp-render,sec:exp-policyeval}).

\textbf{Real-robot experiments.}
We measure policy transfer and simulator agreement separately. In the transfer experiment (\Cref{sec:exp-omp}), we vary the training data and measure task completion on hardware. In the closed-loop experiment (\Cref{sec:exp-policyeval}), we run a policy from corresponding initial conditions in simulation and on hardware, then compare success rates across task conditions. The transfer study includes three tabletop and two mobile settings. The simulator study covers six tasks and ten pairs of simulated and real-robot success rates.

\textbf{Video fidelity and baselines.}
ManipArena-100 holds out 100 episodes from ManipArena~\citep{sun2026maniparena} (80 bottle-placement and 20 tableware-arrangement clips of 158 frames at 20\,fps and $480\times832$). We evaluate released checkpoints of BWM, Cosmos3-Nano-Sim-Bimanual, GE-Sim 2.0 G02, GigaWorld-1 Pro, and Ropedia W0 without fine-tuning, using each model's native action and camera inputs (\Cref{app:eval-details}). Across the 157 generated frames per clip, we report PSNR, SSIM, LPIPS, Clean-FID, I3D FVD-157, and five VBench metrics on a 0--100 scale: subject consistency (SC), background consistency (BC), motion smoothness (MS), aesthetic quality (AQ), and imaging quality (IQ).

\textbf{Multi-view execution.}
We evaluate synchronized head and wrist generation on TriWorldBench val100 across 50 RoboTwin tasks. Additional 30\,s single-view and multi-view rollouts on WorldOracle-Core (AgiBot G2) appear in \Cref{app:eval-details} (\Cref{tab:worldoracle}).

\textbf{Camera control and revisits.}
We evaluate camera tracking and visual memory on 160 trajectories from SANA-WM-Bench and 104 manipulation trajectories from our in-house embodied benchmark, where the camera departs and later returns near an earlier pose amid robot motion, object interactions, and occlusions. We evaluate camera pose accuracy quantitatively and assess visual memory qualitatively across revisited views (\Cref{sec:exp-compare}; protocols and dataset breakdowns in \Cref{app:eval-details}).

\endgroup
\subsection{Real-Time Distillation and Temporal Drift}
\label{sec:exp-distill}

We test whether distillation preserves visual fidelity when the denoising budget falls from 30 to four steps. We evaluate all five configurations on the same 83 held-out trajectories from five robot and egocentric datasets. Each sequence contains nine consecutive chunks of 17 frames at $480\times832$ resolution. We score the 152 frames after the initial observation using the full H3 decoder. Both distilled students use checkpoints from iteration 700 (\Cref{app:distill-eval}).

\paperfigurehere[0.24\textheight]{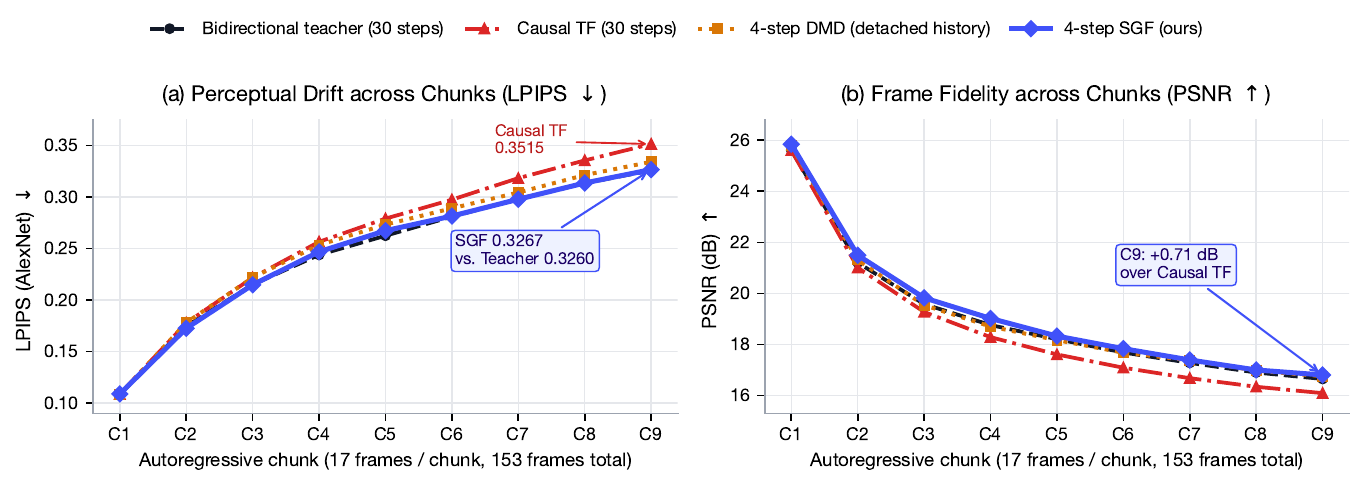}{\textbf{Temporal drift over nine chunks.} We report mean LPIPS and PSNR for each 17-frame chunk. The separation between the teacher-forced causal model and the bidirectional teacher increases as more generated frames enter the history.\label{fig:distill-drift}}

\begin{table}[!t]
  \centering
  \small
  \renewcommand{\arraystretch}{1.46}
  \caption{\textbf{Effect of causal generation and four-step distillation.} All configurations use the same 83 trajectories. Bold indicates the better of the two Stage~5 students for each metric.\label{tab:stageablation}}
  \begin{tabularx}{\linewidth}{>{\raggedright\arraybackslash}Xccccc}
    \toprule
    Model & Steps & PSNR $\uparrow$ & LPIPS $\downarrow$ & Clean-FID $\downarrow$ & FVD-152 $\downarrow$ \\
    \midrule
    Stage~1: Bidirectional teacher (33B) & 30 & 19.06 & 0.248 & 38.32 & 256.9 \\
    \midrule
    Stage~3: Causal AR (teacher forcing) & 30 & 18.62 & 0.262 & 40.98 & 292.8 \\
    Stage~3: Causal AR (teacher forcing) & 4 & 19.34 & 0.265 & 54.18 & 436.7 \\
    \midrule
    Stage~5: 4-step DMD & 4 & 19.10 & 0.255 & 43.58 & 316.0 \\
    Stage~5: 4-step SGF (ours) & 4 & \textbf{19.24} & \textbf{0.249} & \textbf{39.16} & \textbf{293.0} \\
    \bottomrule
  \end{tabularx}
\end{table}

\textbf{Effect of the sampling budget.}
Reducing the Stage~3 model from 30 steps to four increases PSNR from 18.62 to 19.34\,dB, yet Clean-FID deteriorates from 40.98 to 54.18 and FVD from 292.8 to 436.7 (\Cref{tab:stageablation}). The four-step outputs lose fine texture despite the increase in PSNR.

\textbf{Effect of gradients through history.}
We compare two four-step students. SGF propagates gradients through cached context, whereas DMD detaches the history. SGF reduces Clean-FID from 43.58 to 39.16 and FVD from 316.0 to 293.0. The latter is close to the 30-step causal model (292.8) but remains above the bidirectional teacher (256.9).

By the ninth chunk, SGF reaches an LPIPS of 0.3267, compared with 0.3260 for the bidirectional teacher and 0.3515 for the teacher-forced causal model (\Cref{fig:distill-drift}). Its PSNR exceeds the causal model by 0.71\,dB at that point. The optimized streaming implementation reaches 67.0\,fps (\Cref{tab:latency}). We measure drift over 153 frames and report longer interactive rollouts separately in \Cref{fig:realtime}.

\begingroup
\setlength{\parskip}{0.9em}
\setlength{\floatsep}{17pt plus 2pt minus 2pt}
\setlength{\textfloatsep}{18pt plus 2pt minus 2pt}
\subsection{Comparison with Existing World Models}
\label{sec:exp-compare}
\textbf{Video fidelity on ManipArena-100.}
MoRA-World achieves the best scores on all five reference-based metrics (\Cref{tab:compare}). PSNR exceeds Ropedia W0 by 2.96\,dB. Relative to Cosmos3-Nano-Sim-Bimanual, the strongest baseline on both distributional metrics, Clean-FID falls by 32.2\% and FVD by 39.4\%. MoRA-World also ranks first in background consistency and aesthetic quality and second on the other three VBench metrics.

\begin{figure}[t]
  \centering
  \includegraphics[width=\linewidth]{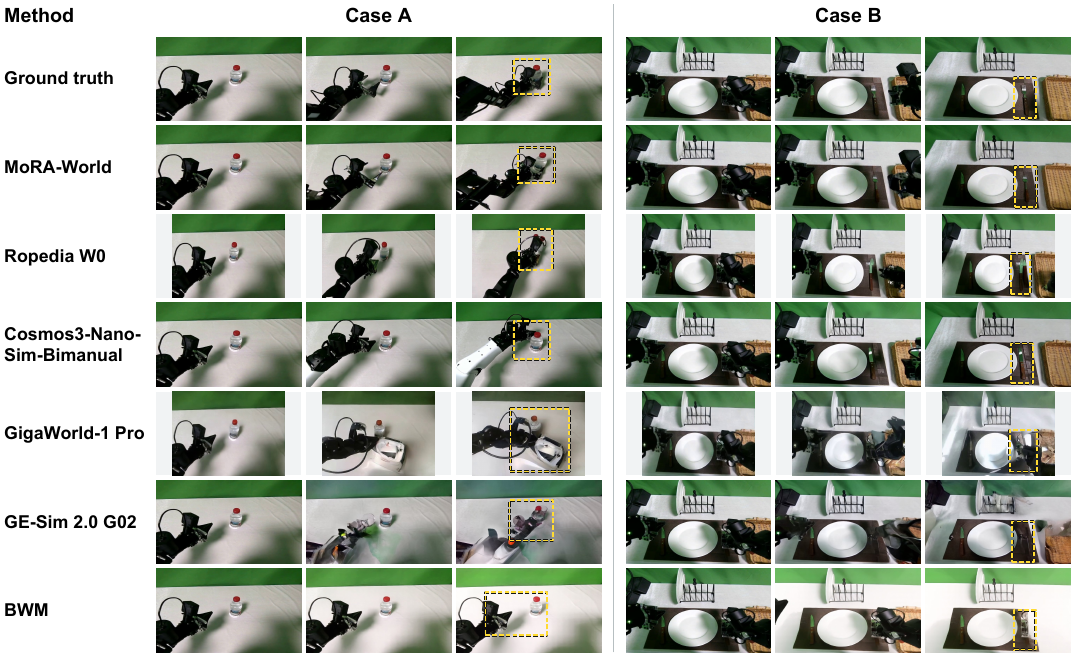}
  \caption{\textbf{Qualitative comparison on ManipArena-100.} In Case A, the robot reaches for and grasps a bottle. In Case B, the robot places a fork beside a plate and withdraws its gripper. Yellow dashed boxes highlight regions of interest for visual comparison. In Case A, BWM stops short of the bottle, while Ropedia W0 renders two bottle caps. In Case B, Cosmos3-Nano-Sim-Bimanual alters the shape of the fork, while GE-Sim 2.0 G02 omits it entirely. MoRA-World accurately captures the bottle grasp and preserves the fork's position relative to the plate after the gripper withdraws.}
  \label{fig:maniparena-qualitative}
\end{figure}

\begin{table}[t]
  \centering
  \caption{\textbf{Video fidelity and perceptual quality on ManipArena-100.} Bold and underlined values indicate the best and second-best results, respectively.\label{tab:compare}\label{tab:compare-vbench}}
  \small
  \setlength{\tabcolsep}{3.6pt}
  \renewcommand{\arraystretch}{1.34}
  \resizebox{\linewidth}{!}{%
  \begin{tabular}{@{}lrrrrr@{\hspace{10pt}}rrrrr@{}}
    \toprule
    & \multicolumn{5}{c}{Reference-based metrics} & \multicolumn{5}{c}{VBench quality metrics} \\
    \cmidrule(lr){2-6}\cmidrule(lr){7-11}
    Method & PSNR (dB) $\uparrow$ & SSIM $\uparrow$ & LPIPS $\downarrow$ & FID $\downarrow$ & FVD $\downarrow$ & SC $\uparrow$ & BC $\uparrow$ & MS $\uparrow$ & AQ $\uparrow$ & IQ $\uparrow$ \\
    \midrule
    BWM (zero-shot transfer) & 11.64 & 0.6627 & 0.4310 & 65.90 & 609.87 & 91.19 & \underline{95.19} & \textbf{99.55} & 40.04 & 67.97 \\
    Cosmos3-Nano-Sim-Bimanual & 14.20 & 0.6556 & 0.4103 & \underline{45.63} & \underline{325.73} & 91.71 & 94.84 & 99.27 & \underline{40.92} & \textbf{70.91} \\
    GE-Sim 2.0 G02 & 14.18 & 0.6664 & 0.4832 & 86.92 & 1145.24 & 84.24 & 90.92 & 98.33 & 36.95 & 61.99 \\
    GigaWorld-1 Pro & 13.42 & 0.6292 & 0.5031 & 77.77 & 590.36 & 86.84 & 91.76 & 98.90 & 33.57 & 66.80 \\
    Ropedia W0 & \underline{15.78} & \underline{0.7038} & \underline{0.3405} & 46.81 & 372.46 & \textbf{92.46} & 94.07 & 99.25 & 39.70 & 65.42 \\
    \midrule
    \textbf{MoRA-World (Stage~2, ours)} & \textbf{18.74} & \textbf{0.7374} & \textbf{0.2340} & \textbf{30.93} & \textbf{197.53} & \underline{92.09} & \textbf{95.56} & \underline{99.31} & \textbf{41.13} & \underline{68.26} \\
    \bottomrule
  \end{tabular}}
\end{table}

The two examples in \Cref{fig:maniparena-qualitative} illustrate distinct errors in manipulation videos. One concerns the point of contact during grasping. The other concerns whether the placed object remains visible after the gripper withdraws.

\Needspace{7\baselineskip}
\textbf{Three-view generation on TriWorldBench.}
We evaluate Stage~2 without retrieval memory on 100 RoboTwin validation episodes from TriWorldBench.\footnote{\url{https://github.com/TriWorldBench/TriWorldBench}} MoRA-World achieves the highest overall score (56.92), followed by OpenDW (55.44) and GigaWorld-1 Pro (48.55). MoRA-World leads on physics and 3D coherence, temporal consistency, and visual quality. OpenDW leads on tri-view consistency, task alignment, and motion~quality~(\Cref{tab:compare-triworld}).

\begin{figure}[t]
  \centering
  \includegraphics[width=\linewidth]{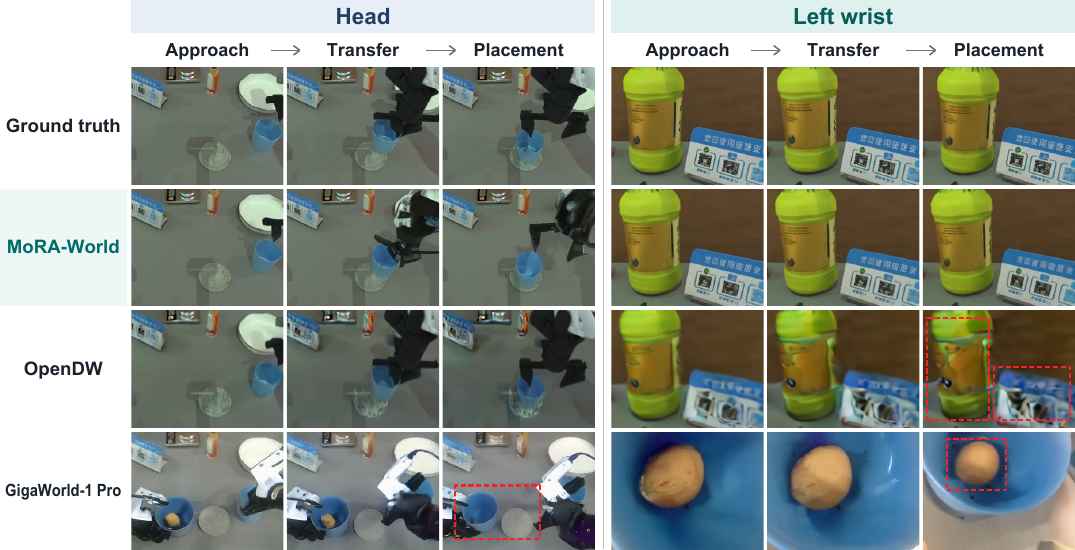}
  \caption{\textbf{Three-view generation on TriWorldBench.} The right arm should place the cup on the coaster while the left arm remains still. The head view (left) shows the final placement. The left wrist view (right) shows changes to nearby objects. GigaWorld-1 Pro appears to grasp with the left arm and leaves the cup beside the coaster. Red boxes mark errors.}
  \label{fig:triworld-blue-cup}
\end{figure}

\begin{table}[t]
  \centering
  \renewcommand{\arraystretch}{1.60}
  \setlength{\tabcolsep}{2.5pt}
  \caption{\textbf{Joint three-view generation on TriWorldBench val100.} The TWB score averages all 19 metrics, while each category averages its constituent metrics. Higher scores are better. \label{tab:compare-triworld}}
  \begin{tabularx}{\linewidth}{lYYYYYYY}
    \toprule
    Method & \shortstack{TWB\\score} & \shortstack{Tri-view\\consistency} & \shortstack{Task\\alignment} & \shortstack{Physics\\\& 3D} & \shortstack{Motion\\quality} & \shortstack{Temporal\\consistency} & \shortstack{Visual\\quality} \\
    \midrule
    GigaWorld-1 Pro & 48.55 & 62.68 & 45.96 & 46.98 & 31.39 & 58.32 & 22.70 \\
    OpenDW & 55.44 & \textbf{72.98} & \textbf{68.37} & 38.70 & \textbf{36.65} & 61.06 & 19.97 \\
    \midrule
    MoRA-World & \textbf{56.92} & 70.71 & 63.98 & \textbf{58.01} & 35.13 & \textbf{63.44} & \textbf{26.79} \\
    \bottomrule
  \end{tabularx}
\end{table}

\FloatBarrier
\Cref{fig:triworld-blue-cup} shows a case in which both OpenDW and MoRA-World place the cup on the coaster. The markings on the bottle and card remain stable in the MoRA-World wrist view and blur in OpenDW.

\textbf{Camera tracking on SANA-WM-Bench.}
We evaluate Cosmos3-Nano-Sim-Bimanual, Ropedia W0, and the four-step Stage~5 SGF model with and without retrieval memory on 80 simple and 80 hard trajectories.\footnote{\url{https://github.com/NVlabs/Sana/blob/main/docs/sana-wm-bench.md}} Each trajectory contains 961 poses over 60\,s at 16\,fps. Memory reduces rotation error from $52.73^\circ$ to $37.49^\circ$ on simple trajectories and from $63.31^\circ$ to $52.25^\circ$ on hard trajectories (\Cref{tab:compare-camera}). Cosmos3-Nano-Sim-Bimanual achieves the lowest simple-split translation error. MoRA-World with memory leads on all three hard-split metrics. \Cref{fig:camera-sana} shows that retrieval memory helps MoRA-World follow the requested camera rotations more closely in both scenes.

\begin{figure}[t]
  \centering
  \includegraphics[width=\linewidth]{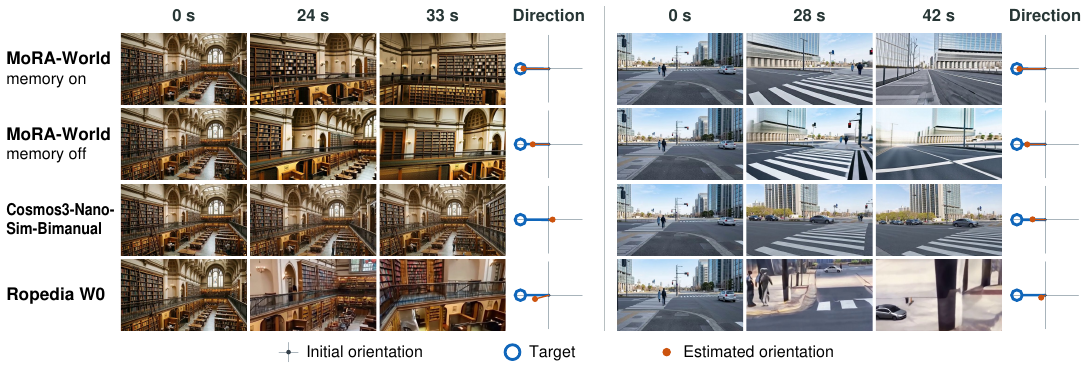}
  \caption{\textbf{Camera control on SANA-WM-Bench.} Both trajectories call for a turn of about $90^\circ$. With memory enabled, MoRA-World turns from the arched windows toward the bookshelves (left) and from the crosswalk to face along the sidewalk (right). With memory disabled, it turns less in both scenes. Cosmos3-Nano-Sim-Bimanual fails to follow the requested turn in the library and under-rotates in the street scene. Ropedia W0 deviates substantially from the target orientation in both scenes and exhibits pronounced visual distortions in the street scene. Blue rings mark the target yaw and pitch relative to the first frame. Orange dots show the estimated orientation in the last frame shown.\label{fig:camera-sana}}
\end{figure}

\begin{table}[t]
  \centering
  \setlength{\tabcolsep}{2.5pt}
  \caption{\textbf{Camera control on SANA-WM-Bench.} All models follow camera trajectories without robot actions. R, T, and C denote rotation error in degrees, relative translation error, and CamMC\_rel. Lower is better.\label{tab:compare-camera}}
  \renewcommand{\arraystretch}{1.60}\begin{tabularx}{\linewidth}{p{5.0cm}YYYYYY}
    \toprule
    & \multicolumn{3}{c}{Simple (60\,s)} & \multicolumn{3}{c}{Hard (60\,s)} \\
    \cmidrule(lr){2-4}\cmidrule(lr){5-7}
    Method & R $\downarrow$ & T $\downarrow$ & C $\downarrow$ & R $\downarrow$ & T $\downarrow$ & C $\downarrow$ \\
    \midrule
    Cosmos3-Nano-Sim-Bimanual & 64.38 & \textbf{1.2043} & 1.8811 & 67.76 & 1.3326 & 2.0959 \\
    Ropedia W0 & 82.56 & 1.5288 & 2.4496 & 106.20 & 1.6205 & 2.7877 \\
    \midrule
    MoRA-World, memory off & 52.73 & 1.3885 & 1.9141 & 63.31 & 1.3445 & 2.0805 \\
    MoRA-World, memory on ($k{=}5$) & \textbf{37.49} & 1.2408 & \textbf{1.6101} & \textbf{52.25} & \textbf{1.2010} & \textbf{1.7868} \\
    \bottomrule
  \end{tabularx}
\end{table}

\textbf{Camera tracking during manipulation.}
All models receive the initial image and camera trajectory. Ropedia W0 and both MoRA-World variants also receive the recorded actions (\Cref{tab:compare-camera-embodied}).

\FloatBarrier
\begin{figure}[t]
  \centering
  \includegraphics[width=\linewidth]{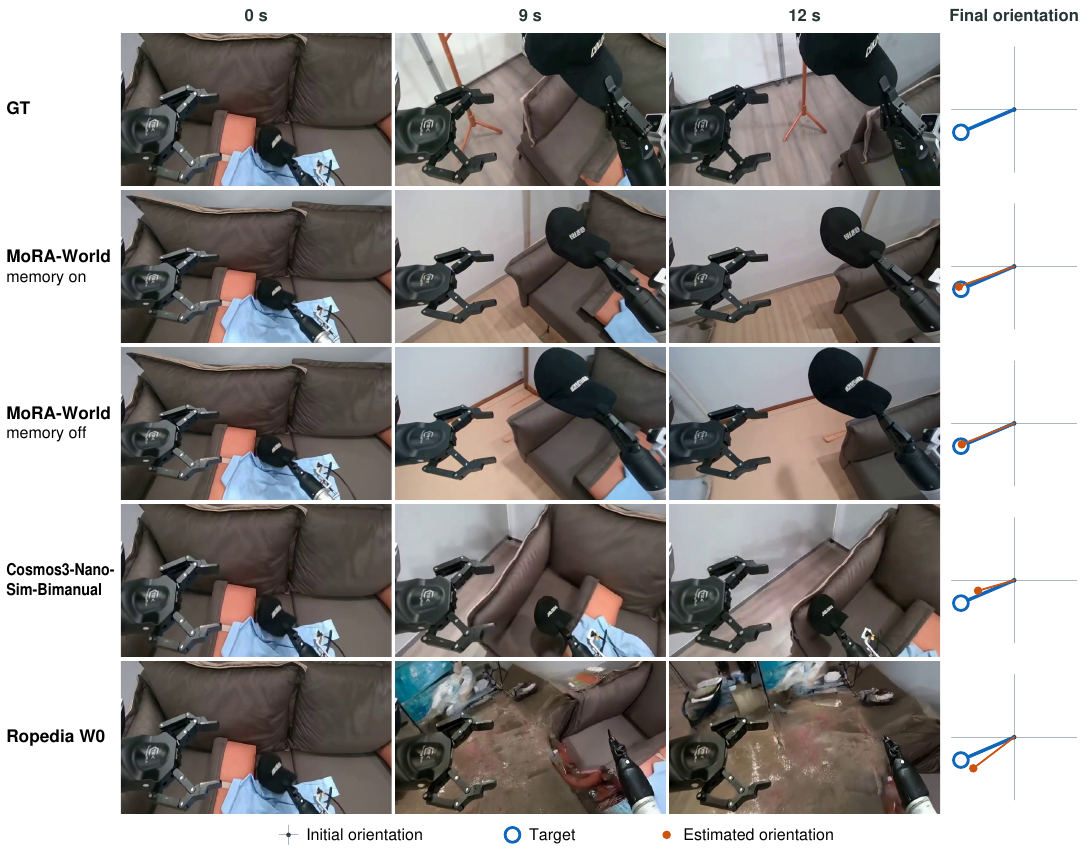}
  \caption{\textbf{Camera control on our embodied benchmark.} At 12\,s, both MoRA-World variants closely match the requested $38^\circ$ change in yaw, turning about $39^\circ$ with memory and $37^\circ$ without it. Cosmos3-Nano-Sim-Bimanual turns only $26^\circ$, leaving more of the seat in view. Ropedia W0 introduces pronounced visual artifacts that distort the floor and furniture. Blue rings and orange dots show the target and estimated yaw and pitch relative to the first frame.\label{fig:camera-embodied}}
\end{figure}

In preliminary experiments, Cosmos3 showed limited responsiveness to the prescribed camera motion when jointly conditioned on robot actions and camera trajectories. We therefore evaluate Cosmos3 using its camera-only conditioning mode.

\begin{table}[t]
  \centering
  \small
  \setlength{\tabcolsep}{3pt}
  \caption{\textbf{Camera control during manipulation.} We report mean camera tracking errors over 104 manipulation trajectories from our in-house embodied benchmark, using the same metrics as in \Cref{tab:compare-camera}. Lower values indicate better camera control.\label{tab:compare-camera-embodied}}
  \renewcommand{\arraystretch}{1.3}\begin{tabularx}{\linewidth}{p{4.7cm}YYY}
    \toprule
    Method & RotErr ($^\circ$) $\downarrow$ & TransErr\_rel $\downarrow$ & CamMC\_rel $\downarrow$ \\
    \midrule
    Cosmos3-Nano-Sim-Bimanual & 19.54 & 0.1079 & 0.4631 \\
    Ropedia W0 & 65.00 & 0.2197 & 1.3547 \\
    \midrule
    MoRA-World, memory off & 28.57 & 0.1568 & 0.6316 \\
    MoRA-World, memory on ($k{=}5$) & \textbf{13.82} & \textbf{0.0940} & \textbf{0.3516} \\
    \bottomrule
  \end{tabularx}
\end{table}

For MoRA-World, enabling retrieval memory reduces mean rotation error from $28.57^\circ$ to $13.82^\circ$ and relative translation error from 0.1568 to 0.0940. MoRA-World with memory achieves the lowest errors on all three metrics.

\Cref{fig:camera-embodied} shows an example in which both MoRA-World variants closely follow the requested camera rotation.

\endgroup
\begingroup
\setlength{\parskip}{0.85em}
\textbf{Visual memory across camera revisits.}
We use the same four-step SGF model as in the camera control experiments to evaluate the effect of retrieval memory.

Accurate camera motion alone does not establish whether a model preserves object identity. Since image similarity metrics can favor insufficient camera motion and may poorly reflect perceptual consistency across revisits, we evaluate visual memory qualitatively.

\FloatBarrier
We compare views of the same region before and after an excursion, first on a supermarket trajectory (\Cref{fig:memory-supermarket}) and then during manipulation (\Cref{fig:memory-embodied}).

\begin{figure}[!t]
  \centering
  \includegraphics[width=\linewidth]{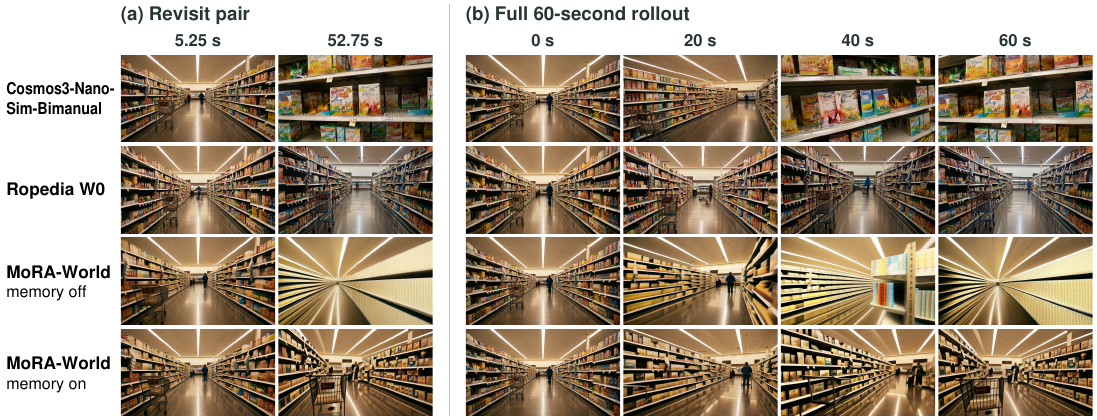}
  \caption{\textbf{Memory evaluation on SANA-WM-Bench.} (a) A revisit pair showing the initial observation at 5.25\,s and the return to nearly the same camera pose at 52.75\,s. (b) Frames sampled across the 60\,s rollout. With memory enabled, MoRA-World preserves the aisle layout and keeps individual products and the shopping cart recognizable on return. Without memory, the shelves stretch into streaks and product details disappear. Cosmos3-Nano-Sim-Bimanual ends in a close-up of a shelf. Ropedia W0 retains a frontal view of the aisle with little camera motion.\label{fig:memory-supermarket}}
\end{figure}

In the manipulation examples, the washer dial and the pair of bowls provide local landmarks for assessing whether the model restores the original scene geometry.

\begin{figure}[!t]
  \centering
  \includegraphics[width=\linewidth]{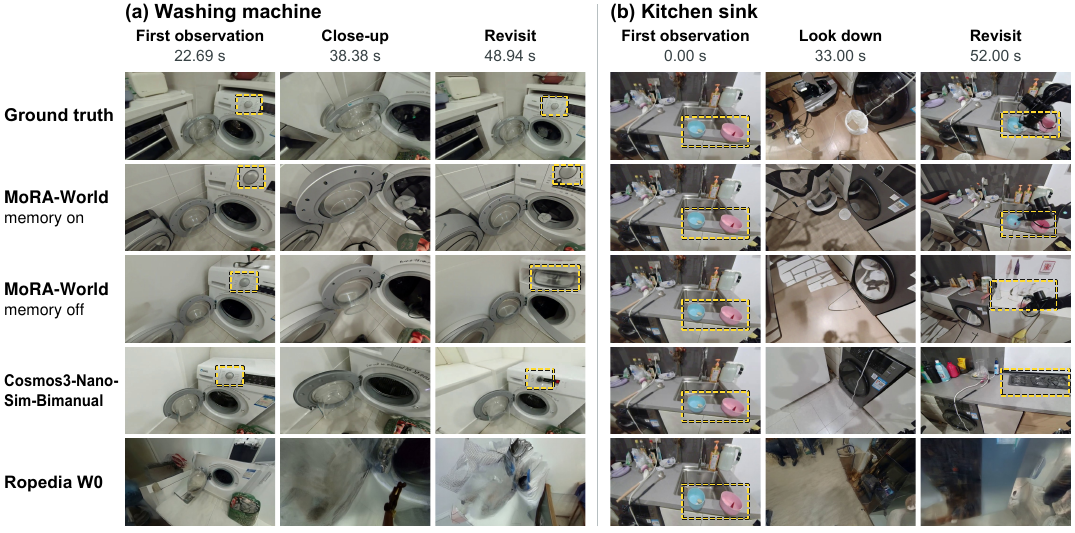}
  \caption{\textbf{Memory evaluation on our embodied benchmark.} Dashed boxes highlight the washer controls and the area around the bowls. (a) MoRA-World with memory preserves the round dial. Without memory, the dial becomes a horizontal recess. Cosmos3-Nano-Sim-Bimanual shows a smaller, darker knob. (b) At 52\,s, MoRA-World with memory recovers the sink and both bowls. Without memory, the sink disappears. Cosmos3-Nano-Sim-Bimanual replaces it with a stovetop. Ropedia W0 loses the original layout in both scenes.\label{fig:memory-embodied}}
\end{figure}

\endgroup
\Needspace{6\baselineskip}
\input{articles/omp-results}

\begingroup
\Needspace{8\baselineskip}
\setlength{\parskip}{0.46em}
\subsection{Closed-Loop Policy Evaluation in MoRA-World}
\label{sec:exp-policyeval}
We test whether success rates in MoRA-World track those measured on hardware across in-domain (ID) and out-of-domain (OOD) conditions. For each task condition, we calculate one success rate on hardware and one in simulation. We report the Pearson correlation and mean absolute error (MAE) across these pairs of rates.

\textbf{Paired rollouts.}
Each rollout starts from recorded camera views and a calibrated scene. At each decision step, PhysX applies the policy's actions and updates the scene. MoRA-World renders the resulting views, which the policy uses to predict its next actions.

For mobile manipulation, we register the three fisheye views to subpixel precision and initialize the rigid-body simulation with a median contact penetration of 0.03\,mm. The four-step renderer takes synchronized L3 views from the head and wrist cameras.

\textbf{Tabletop tasks and sampling.}
On the dual-arm YAM platform, we evaluate task-specific $\pi_{0.5}$ policies for bottle placement, apple placement in a bowl, and drawer closing. The analysis includes ten real-world and simulation pairs per task condition, totaling 60 pairs across six conditions.

\textbf{Mobile tasks and sampling.}
On the wheeled dual-arm platform, we evaluate Xiaomi XR-1 policies~\citep{team2026xiaomi} on 27 paired trials across three tasks. We evaluate bottle grasping in a familiar wooden refrigerator (ID) and an unseen black refrigerator (OOD). The other two tasks are opening the black refrigerator door (OOD) and grasping a hotel waste bin (ID).\par

\begin{figure}[!t]
  \centering
  \safegraphic[width=\linewidth]{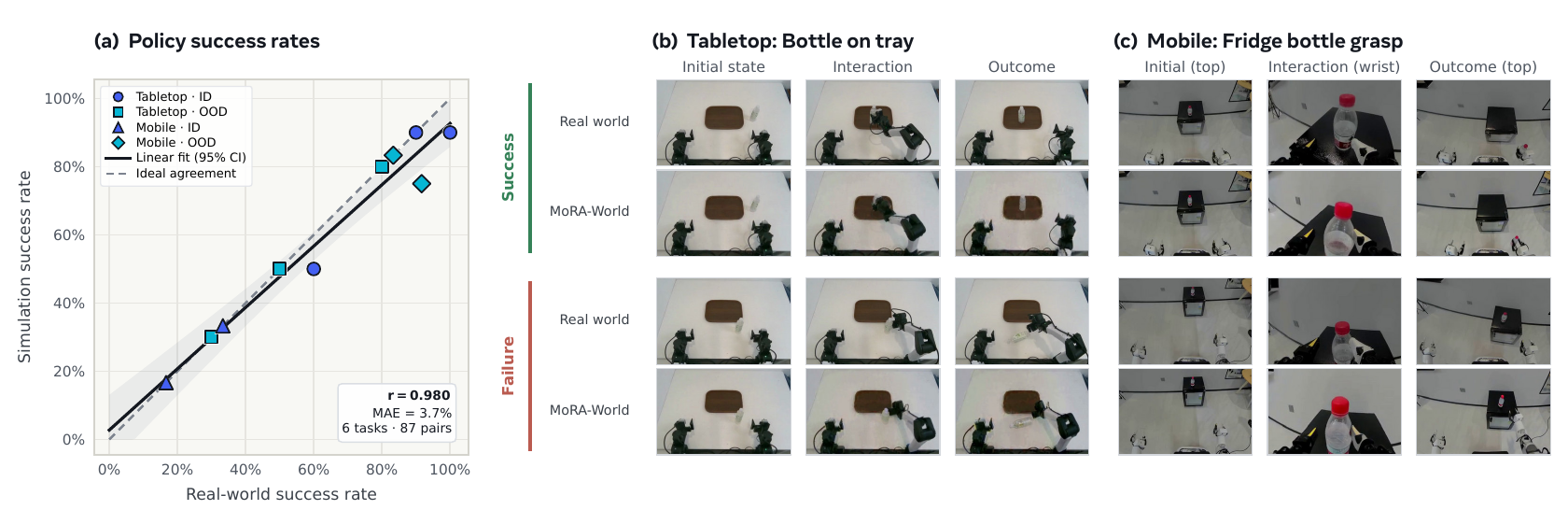}{0.34\textheight}
  \caption{\textbf{Simulated and real-robot success rates.} (a) Each point represents one of ten conditions across 87 paired trials. The solid line shows the fitted relationship and the dashed line indicates equal success rates. (b) A successful bottle placement and an off-center release that tips the bottle. (c) Successful and failed bottle grasps in an unseen refrigerator, shown from the head and wrist cameras.\label{fig:policyeval}}
\end{figure}

\textbf{Agreement across conditions.}
Across the ten conditions, simulated and real-robot success rates had a Pearson correlation of $r=0.980$ and an MAE of 3.7\% (\Cref{fig:policyeval}a). The corresponding values were $r=0.981$ and 3.3\% for tabletop manipulation and $r=0.980$ and 4.2\% for mobile manipulation. On the mobile platform, simulated and hardware rates coincide for the two ID tasks (16.7\% and 33.3\%) and for OOD door opening (83.3\%). The largest mobile discrepancy occurs for OOD bottle grasping, with 75.0\% success in simulation and 91.7\% on hardware.

\endgroup

%% file: articles/omp-results.tex
\begingroup
\setlength{\parskip}{0.75em}
\setlength{\floatsep}{16pt plus 2pt minus 2pt}
\setlength{\textfloatsep}{18pt plus 2pt minus 2pt}
\subsection{OMP for Real-Robot Generalization}
\label{sec:exp-omp}
We compare Real with OMP on three tabletop tasks and Base with Base~+~OMP on two mobile tasks. \Cref{fig:omp-tabletop} pairs Real and Real~+~OMP trials on the same tabletop layouts.

\newcommand{\omprow}[4]{%
  \noindent\begin{minipage}{\linewidth}%
    \setlength{\parskip}{0pt}%
    \includegraphics[page=#1,width=\linewidth]{figures/omp/omp-transfer.pdf}\par
    \vspace{1.5pt}%
    \noindent\small\textbf{\textcolor{paperblue}{(#2)}}\enspace #3\hfill #4%
  \end{minipage}\par}
\newcommand{\ompvideo}[3]{\href{https://morphi-ai.github.io/world-engine/?task=#1\&layout=#2\&trial=#3\#trial-player}{\sffamily\bfseries\raisebox{.1ex}{\scriptsize$\blacktriangleright$}\,video}}

\begin{figure}[!t]
  \setlength{\parskip}{0pt}
  \omprow{1}{a}{\textbf{Fruit sorting}\enspace Real\enspace $\cdot$\enspace Layout~3\enspace $\cdot$\enspace Failure}%
    {\ompvideo{dp5}{3}{2}}
  \vspace{10pt}
  \omprow{2}{b}{\textbf{Fruit sorting}\enspace Real + OMP\enspace $\cdot$\enspace Layout~3\enspace $\cdot$\enspace Success}%
    {\ompvideo{dp5}{3}{2}}
  \vspace{16pt}
  \omprow{3}{c}{\textbf{Bottle on tray}\enspace Real\enspace $\cdot$\enspace Layout~2\enspace $\cdot$\enspace Failure}%
    {\ompvideo{dp0}{2}{2}}
  \vspace{10pt}
  \omprow{4}{d}{\textbf{Bottle on tray}\enspace Real + OMP\enspace $\cdot$\enspace Layout~2\enspace $\cdot$\enspace Success}%
    {\ompvideo{dp0}{2}{2}}
  \vspace{16pt}
  \omprow{5}{e}{\textbf{Close drawer}\enspace Real\enspace $\cdot$\enspace Layout~2\enspace $\cdot$\enspace Failure}%
    {\ompvideo{dp8}{2}{1}}
  \vspace{10pt}
  \omprow{6}{f}{\textbf{Close drawer}\enspace Real + OMP\enspace $\cdot$\enspace Layout~2\enspace $\cdot$\enspace Success}%
    {\ompvideo{dp8}{2}{1}}
  \vspace{3pt}
  \caption{\textbf{Selected tabletop trials with Real and Real~+~OMP.} Each video link opens the same layout and trial for all three policies on the \href{https://morphi-ai.github.io/world-engine/\#trial-player}{project website}, which hosts all 90 recordings.\label{fig:omp-tabletop}}
\end{figure}
\FloatBarrier
\textbf{Generalization across layouts.}
For fruit sorting and bottle placement, we train the same policy architecture on 25 real demonstrations or 25 OMP trajectories generated from one demonstration per task. We run two trials on each of five held-out layouts. OMP increases the number of layouts with at least one success from two to five for fruit sorting and from one to four for bottle placement. Training on 25 real and 25 OMP trajectories per task yields 10/10 and 8/10 successes, respectively (\Cref{fig:ompresults}a).

\textbf{Learning from execution failures.}
Using the camera calibration in \Cref{sec:omp-align}, we estimate the cabinet pose and remaining drawer opening from images of failed attempts. OMP replans the bracing and pushing motions from these states (\Cref{sec:omp-deploy}). We add nine such DAgger demonstrations to the OMP data. Across five layouts, success is 40\% (4/10) for Real and 80\% (8/10) for both OMP and Real~+~OMP (\Cref{fig:ompresults}a).

\begin{figure}[!t]
  \setlength{\parskip}{0pt}
  \omprow{7}{a}{\textbf{Non-empty bin}\enspace Base\enspace $\cdot$\enspace No pickup}{}
  \vspace{16pt}
  \omprow{8}{b}{\textbf{Non-empty bin}\enspace Base + OMP\enspace $\cdot$\enspace Bottle deposited}{}
  \vspace{20pt}
  \omprow{9}{c}{\textbf{Tipped bin}\enspace Base\enspace $\cdot$\enspace Bin still tipped}{}
  \vspace{16pt}
  \omprow{10}{d}{\textbf{Tipped bin}\enspace Base + OMP\enspace $\cdot$\enspace Bottle deposited}{}
  \vspace{3pt}
  \caption{\textbf{Mobile litter collection on the real robot.} Each row follows one trial from the starting scene to the outcome. In the tipped-bin setting, the robot must first stand the bin upright before depositing the bottle.\label{fig:omp-mobile-trials}}
\end{figure}

\begin{figure}[!t]
  \centering
  \includegraphics[page=11,width=\linewidth]{figures/omp/omp-transfer.pdf}
  \caption{\textbf{Real-robot success rates.} Each bar summarizes ten trials. The arrows compare Real with OMP in (a) and Base with Base~+~OMP in (b). Green bars show the Real~+~OMP results.\label{fig:ompresults}}
\end{figure}

\FloatBarrier
\textbf{Adaptation to new task conditions.}
We adapt a $\pi_{0.5}$ policy pretrained on 132 hours of real-robot data to two litter collection tasks (\Cref{fig:omp-mobile-trials}). We fine-tune separate copies on 42 OMP trajectories for the non-empty bin and 90 for the tipped bin. The base policy completes no deposits in either condition. After fine-tuning, the policy deposits the bottle in 6/10 trials with a non-empty bin and 4/10 with a tipped bin (\Cref{app:omp-litter,app:omp-tipped}). Mean success across the five tasks rose from 18\% to 66\% (\Cref{fig:ompresults}).
\endgroup

%% file: articles/09_limitations.tex
\section{Limitations and Future Work}
\label{sec:limitations}
MoRA-World retrieves views by frustum overlap (\Cref{sec:memory}). An old view may show a moved object in its former position. Tracking motion could help update only the regions that have changed.

OMP reuses the demonstrated contact sequence across layouts. Our tabletop tests cover five layouts per task (\Cref{sec:exp-omp}). Deformable objects may require replanning grasps as their shape changes.

Success rates agree closely across ten conditions (\Cref{fig:policyeval}). For policy selection, the next test is whether simulation and hardware rank policies in the same order on one task with matched initial layouts.

%% file: articles/10_conclusion.tex
\section{Conclusion}
\label{sec:conclusion}
We introduced MoRA-World, a hybrid neural simulator that pairs explicit structural guidance with video generation to render synchronized robot camera views. Instead of asking physics engines to reproduce real-world appearance or asking video models to infer every contact from pixels alone, MoRA-World adapts to whatever geometric structure is available: lightweight gripper trajectories for live VR teleoperation, and simulated robot and scene geometry for policy learning and evaluation.

Combining a shared cross-embodiment action space, camera-aware attention, viewpoint memory, and few-step distillation, the same framework spans interactive control, data generation, and policy testing. It supports real-time VR teleoperation over long horizons, enables OMP to turn single demonstrations and execution failures into multiview training data that improves real-robot generalization across tabletop and mobile tasks, and closes the observation loop so policies can be evaluated in simulation under matched initial conditions. Separating physical structure from visual rendering provides a practical world robots can practice in, letting policies learn across varied layouts and failures and be tested before reaching hardware.

%% file: articles/11_contributors.tex
\section{Contributors}
\label{sec:contributors}
\begingroup
\setlength{\parskip}{0pt}
\renewcommand{\arraystretch}{1.80}
\setlength{\aboverulesep}{8pt}
\setlength{\belowrulesep}{8pt}
\setlength{\tabcolsep}{0pt}
\noindent\begin{tabularx}{\linewidth}{@{}>{\sffamily\bfseries}p{100pt}*{4}{>{\raggedright\arraybackslash}X}@{}}
\toprule
Base Model & Ye~Fang$^{*}$ & Shuai~Yang$^{*}$ & Xin~Ma$^{*}$ & Yixuan~Li$^{*}$ \\
\midrule
Data & Maoke~Yang & Gengxiong~Zhuang & Weizhi~Xue$^{*}$ & Taoran~Yi$^{*}$ \\
 & Weizhi~Chen & Yuxi~Wei & Fan~Feng & Yikai~Kang \\
 & Biyin~Feng & Yao~Li & & \\
\midrule
Robot Application & Dongzhou~Cheng$^{*}$ & Owen~Cheng$^{*}$ & Xingwu~Zhang$^{*}$ & Gengxiong~Zhuang \\
\midrule
VR Application & Gengxiong~Zhuang$^{*}$ & & & \\
\midrule
Advisors & Chufeng~Tang & Jiaxing~Huang & Jie~Gui & Wenyao~Jin \\
 & Siyuan~Dong & Xiruo~Wang & Tianwei~Lin & Xiaoqing~Ye \\
 & Tai~Wang & Qingqiu~Huang & Tong~Wu$^{\dagger}$ & \\
\bottomrule
\end{tabularx}\par\smallskip
{\small $^{*}$\,Core contributors\qquad $^{\dagger}$\,Project lead\par}
\endgroup
\subsection*{Acknowledgements}
We thank MiniMax for the H3 backbone and our partners for data, compute, and robot hardware.

%% file: articles/A_implementation.tex
\section{Implementation Details}
\label{app:impl}

\subsection{Architecture and Training}
\begin{figure}[!t]
  \paperappendixheading
  \smallskip
  \centering
  \includegraphics[width=\linewidth]{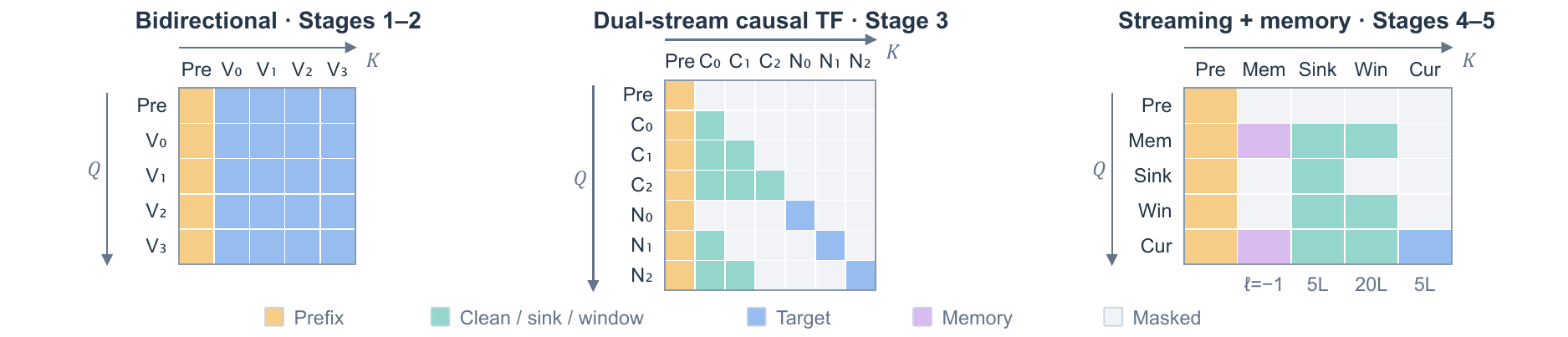}
  \caption{\textbf{Attention masks.} Rows are queries and columns are keys. Stage~3 separates clean history ($C$) from noisy targets ($N$) during teacher forcing. Stages~4--5 use a fixed sink and a sliding window.\label{fig:attention-masks}}
\end{figure}

\begin{table}[!t]
  \centering\small
  \caption{\textbf{MoRA-World architecture.} Patch counts are per latent frame.\label{tab:arch}}
  \begin{tabularx}{\linewidth}{lX}
    \toprule
    Component & Specification \\
    \midrule
    Frozen backbone & MiniMax H3 (33B), 50 DiT blocks, width 5376, 56 heads of dimension 128 \\
    Video tokenizer & Frozen 24-channel VAE, $16\times$ spatial compression, $2\times2$ patches, 5 latents per 17 frames \\
    Single view & $480\times832$ (390 patches) \\
    Three views & $576\times640$ head view and two $288\times384$ wrist views ($360+2\times108=576$ patches) \\
    Conditioning & 20-D camera-frame actions, rank-256 Action AdaLN, parameter-free Camera PRoPE \\
    Adapters & Rank-384 LoRA (2.08B), Action AdaLN (0.51B), and separate rank-384 Memory LoRA \\
    \bottomrule
  \end{tabularx}
\end{table}

\textbf{View packing.} We place the left wrist, right wrist, and head at patch offsets $(0,0)$, $(0,12)$, and $(9,2)$ on a $27\times24$ grid. Skipping the 72 empty patches saves $11.1\%$ of the visual tokens while preserving each view's spatial coordinates.

\textbf{Initialization and noise schedule.} We zero-initialize the Action AdaLN up-projections so the adapter initially leaves H3 unchanged. For $\sigma\sim\mathcal{U}(0,1)$, we use $\tau=1-s\sigma/(1+(s-1)\sigma)$ with $s=12$ for video and $s=3$ for silent audio. We discard the audio output.

\begin{table}[!t]
  \centering\small
  \caption{\textbf{Training schedule.} Inference steps are per clip in Stages~1--2 and per 17-frame chunk thereafter.\label{tab:stages}}
  \begin{tabularx}{\linewidth}{Xrrrrr}
    \toprule
    Stage & Updates & Frames & Batch & Learning rate & Inference steps \\
    \midrule
    1. Bidirectional pretraining & 39.5k & 73 & 80 & $10^{-5}$ & 30--50 \\
    2. Multi-view guidance & 13.3k & 158 & 64--76 & $10^{-5}$ & 30 \\
    3. Causal adaptation & 7.0k & 158 & 80 & $10^{-5}$ & 29--30 \\
    4. Memory LoRA, round 1 & 2.4k & 102 & 24 & $10^{-6}$ & 29--30 \\
    4. Memory LoRA, round 2 & 2.0k & 102 & 144 & $2\times10^{-6}$ & 29--30 \\
    5. Distillation & 500--700$^*$ & 158 & 32 & $10^{-5}$ & 4 \\
    \bottomrule
  \end{tabularx}
  \par{\footnotesize\raggedright $^*$Outer iterations, corresponding to about 99--139 student updates. Stage~4 batches count target chunks. The 102-frame limit applies to the local history and target per forward pass. Retrieved memory may come from earlier observations outside this window.\par}
\end{table}

\textbf{Optimization.} We train in BF16 on NVIDIA A100 GPUs with AdamW and weight decay $0.01$. Stages~1--4 use $\beta=(0.9,0.999)$ and gradient clipping at 1. Stage~5 uses $\beta=(0,0.999)$ and clips at 10.

\textbf{Memory training.}
Both rounds train with teacher forcing on ground-truth history, applying the flow-matching loss only to the target chunk. In round~1, the model conditions on the five most recent chunks and up to four retrieved earlier latent frames. In round~2, it retains the first observed chunk and the four most recent chunks, retrieving up to five additional latent frames from the remaining history. We supervise three consecutive target chunks per sequence in separate forward passes.

Round~2 samples revisit, ordinary interaction, and startup sequences in a $60{:}20{:}20$ ratio, with startup sequences using progressively growing histories. Recent histories are left clean (10\%), perturbed with Gaussian noise (45\%), or spatially downsampled (45\%). In addition, we independently rescale latent channels with 90\% probability and apply 10\% memory dropout.

\textbf{Three-view distillation.}
We adapt the multi-view bidirectional model to autoregressive generation on synchronized head and wrist views using multi-level guidance. We initialize the DMD student from the resulting causal model and use the frozen multi-view bidirectional model as the teacher.

\textbf{Distillation.}\phantomsection\label{app:distill-eval}
The SGF denoiser and history writer share the frozen backbone. Each has 2.59B adapter parameters initialized from Stage~3. After five critic warm-up steps, we update the critic five times per student update. We evaluate both students on the same 83 held-out trajectories using exponentially averaged weights at iteration 700 (\Cref{tab:stageablation}).

\begingroup
\setlength{\parskip}{0.75em}
\subsection{View Memory and Streaming Inference}
\label{app:serving}

\textbf{View retrieval.} We query the head camera at the start, midpoint, and end of each chunk. For each pose, we sample $5\times7$ rays at five depths, the midpoints of equal intervals in $z^3$ for $z\in[0.1,5]$\,m. Overlap $\operatorname{ov}(q,i)$ is the fraction of samples from query $q$ inside view $i$. We discard views with less than 5\% overlap at all three poses.

In \Cref{eq:memory-retrieval}, coverage is the mean over queries of the best overlap with any selected view. Each candidate earns credit for increasing coverage and for its mean overlap across queries. We divide its distance to the nearest query camera by 5\,m and cap the result at 1. Redundancy is $\max_{j\in\mathcal S}\min\{\operatorname{ov}(i,j),\operatorname{ov}(j,i)\}$. Coverage and redundancy start at zero. We use $(\lambda_{\mathrm{ov}},\lambda_d,\lambda_{\mathrm{red}},\lambda_t)=(0.25,0.05,0.20,0.05)$ and a recency time constant of 30\,s.

\begin{algorithm}[!t]
  \caption{\textbf{Four-step SGF inference for VR teleoperation.}}
  \label{alg:inference}
  \linespread{1.14}\small
  \begin{algorithmic}[1]
    \State Cache the first frame and text. Initialize an empty history and view archive.
    \For{each 17-frame chunk}
      \State Project the actions into L1 maps and retrieve up to five archived views if memory is enabled.
      \State Sample five latent frames from Gaussian noise.
      \For{$\tau\in(0,1/37,1/13,1/5)$ in order}
        \State Predict clean latents using the actions, maps, cameras, cached context, and retrieved views.
        \State Re-noise the prediction at the next timestep if another step remains.
      \EndFor
      \State Decode and dispatch the frames, then update the history cache with the clean latents.
      \State Keep the first chunk and four most recent chunks. Archive evicted views if memory is enabled.
    \EndFor
  \end{algorithmic}
\end{algorithm}

\textbf{VR timing.} For the live test at 45\,fps, we causally resample controller poses at each frame timestamp. In controlled replay, we alternate decoders over three runs with Memory LoRA disabled and include cache updates in the cycle time (\Cref{tab:latency}). On two Blackwell GPUs, denoising takes 181.9\,ms and the cache update takes 52.0\,ms per chunk in a separate synchronized profile.

\textbf{Three-view sampling.} At DMD checkpoint 600, the standard sampler uses four steps, five recent chunks, and up to five retrieved entries. The accelerated sampler uses all four steps for the first chunk and steps 1, 3, and 4 thereafter. It keeps one recent chunk and retrieves at most one entry. Each entry contains all three views.

\textbf{Three-view timing.} We use ten 153-frame clips from the training candidate pool, one per task (seed 42). After warm-up, we time two standard and five accelerated runs per clip, from loading cached inputs through MP4 finalization. Each run yields eight intervals between successive encoding completions. At 45\,fps, each interval must fit within $17/45$\,s (377.8\,ms). We measure framewise SSIM against the four-step DMD reference (\Cref{tab:streaming-multiview}).

\endgroup
\Needspace{9\baselineskip}
\subsection{Benchmark Protocols}
\label{app:eval-details}

\begin{table}[!t]
  \centering
  \small
  \setlength{\tabcolsep}{3pt}
  \renewcommand{\arraystretch}{1.11}
  \caption{\textbf{WorldOracle-Core on AgiBot G2.} We group models by single-view (SV) or joint three-view (MV) generation. Bold and underlined scores rank first and second in each column within a group. Evaluation splits differ.\label{tab:worldoracle}}
  \begin{tabularx}{\linewidth}{>{\raggedright\arraybackslash}p{3.35cm}cYYYYYY}
    \toprule
    Model & Mode & SV $\uparrow$ & MV $\uparrow$ & PSC $\uparrow$ & KIAF $\uparrow$ & ISA $\uparrow$ & MVAC $\uparrow$ \\
    \midrule
    GE-Sim 2.0 & MV & \textbf{73.20} & \textbf{79.30} & 70.11 & \textbf{67.79} & \textbf{81.69} & \textbf{97.59} \\
    HWM-AC & MV & 67.81 & 73.23 & \underline{74.96} & 51.82 & 76.66 & 89.49 \\
    OpenDW & MV & 66.48 & 71.54 & 66.99 & 55.07 & 77.38 & 86.71 \\
    GigaWorld-1 & MV & 56.69 & 62.49 & 59.30 & 40.12 & 70.65 & 79.88 \\
    Ctrl-World & MV & 51.51 & 55.23 & 55.44 & 41.10 & 58.00 & 66.40 \\
    MoRA-World$^{\dagger}$ & MV & \underline{71.99} & \underline{76.66} & \textbf{79.95} & \underline{56.05} & \underline{79.96} & \underline{90.67} \\
    \midrule
    BWM & SV & \underline{66.08} & -- & \underline{66.07} & \underline{52.87} & \underline{79.30} & -- \\
    Cosmos 3 & SV & 55.03 & -- & 56.31 & 41.66 & 67.14 & -- \\
    DreamDojo & SV & 52.22 & -- & 57.51 & 44.77 & 54.36 & -- \\
    IRASim & SV & 50.94 & -- & 60.45 & 38.49 & 53.88 & -- \\
    ABot-PhysWorld & SV & 48.48 & -- & 64.39 & 29.02 & 52.04 & -- \\
    Vid2World & SV & 36.94 & -- & 59.80 & 25.00 & 26.03 & -- \\
    MoRA-World$^{\dagger}$ & SV & \textbf{76.86} & -- & \textbf{82.64} & \textbf{64.94} & \textbf{83.00} & -- \\
    \bottomrule
  \end{tabularx}
  \par\vspace{2pt}
  \begin{minipage}{\linewidth}
    \footnotesize
    $^{\dagger}$\,We evaluated MoRA-World locally on 20 public validation trajectories. All other scores come from the certified leaderboard for 80 test trajectories as of December~6, 2026.
  \end{minipage}
\end{table}

\textbf{WorldOracle.} \Cref{tab:worldoracle} reports 30\,s single-view and multi-view rollouts (900 frames per view at 30\,fps; native head $400\times640$, wrists $528\times640$) on WorldOracle-Core for AgiBot G2. We evaluate MoRA-World locally on 20 public validation trajectories and report certified baseline scores from the official 80-trajectory test set across four tasks (weighted equally) for reference. The single-view score (SV) averages physical state correctness (PSC), interaction spatial alignment (ISA), and key interaction area fidelity (KIAF); the multi-view score (MV) adds multi-view action coherence (MVAC). We convert 52-D states to 20-D head-camera actions using forward kinematics. For each 900-frame rollout, we chain six 158-frame windows with five overlapping frames or seven with 22, using only generated visual history in subsequent windows, and select the overlap on the same 20 validation trajectories used for scoring. Local PSC uses GPT-5.6 Luna via the Codex CLI, which may sample differently from the official API. ISA and KIAF use public \texttt{timm} DINO weights.

\textbf{ManipArena-100.} BWM\footnote{\url{https://github.com/boundless-large-model/boundless-world-model}} uses 14-D end-effector and gripper trajectories without a separate camera trajectory, Cosmos3 uses 59-D action and camera inputs, and GE-Sim 2.0 uses three initial views, trajectory bands, and camera rays. We use the native interfaces for GigaWorld-1 Pro and Ropedia W0. We resample head views to 20\,Hz and score the 157 frames after initialization, averaging frame metrics within episodes and then across episodes. Clean-FID uses all 15,700 frames and FVD uses 100 clips. VBench uses 79 frames at 10\,Hz, including the initial frame, with the longer edge resized to 512 pixels. Under BWM's published normalization, 28.83\% of translation entries are clipped on average; it scores 11.95\,dB PSNR / 0.6992 SSIM / 0.4205 LPIPS on bottle placement and 10.41\,dB / 0.5167 / 0.4728 on tableware arrangement (11.18\,dB / 0.6080 / 0.4466 equal-task average).

\textbf{TriWorldBench.} We evaluate 100 episodes across 50 RoboTwin tasks using the initial three views and recorded actions. Where camera poses are required, we estimate them from nominal mounts because episode-specific calibrations are unavailable.

\textbf{Camera control.} Our 104-trajectory embodied benchmark draws manipulation clips from AgiBot (56), Galaxea (37), ManipArena (7), and BEHAVIOR-1K (4), each containing a revisit in which the camera returns to within 7.5\,cm and $7.5^\circ$ of an earlier pose (revisit pairs are identified from ground-truth trajectories and shared across all models). We estimate poses with Pi3X every fourth frame starting from the first and align camera centers to the reference with an Umeyama similarity transform. We report mean rotation error in degrees, mean camera-center distance, and mean Frobenius distance between $3\times4$ camera-to-world matrices.

%% file: articles/B_data_details.tex
\clearpage
\begingroup
\setlength{\parskip}{3pt}
\setlength{\textfloatsep}{11pt plus 2pt minus 2pt}
\setlength{\floatsep}{10pt plus 2pt minus 2pt}
\section{Data Details}
\label{app:data}

\subsection{Pretraining Processing, Filtering and Captioning Details}
\label{app:data-processing}

\Cref{tab:pretrain-sources} summarizes the eight pretraining sources used in Stage~1 (90\% video-disjoint Stage~1 pool: 5,174.9\,h / 8,106,967 73-frame windows; held-out 10\% evaluation split: 574.9\,h / 900,769 windows). Reported hours count unique aligned frames per episode after $17k{+}5$ prefix truncation, without double-counting overlapping windows.

\begin{table}[!t]
  \centering
  \small
  \caption{\textbf{Pretraining corpus breakdown across eight sources.} Eligible Ep.\ counts episodes $\ge 73$ frames after ingestion and captioning across the full corpus (with ultra-long BEHAVIOR-1K recordings split at H3 cycle boundaries). Train Win.\ and Train h report the 73-frame window pool (including end-aligned tail windows) and unique aligned video hours in the 90\% video-disjoint Stage~1 split; training steps and batch sizes appear in \Cref{tab:stages}.\label{tab:pretrain-sources}}
  \begin{tabularx}{\linewidth}{>{\raggedright\arraybackslash}X c c r r r}
    \toprule
    Source & Native Res. & FPS & Eligible Ep. & Train Win. & Train h \\
    \midrule
    AgiBotWorld2025 \citep{bu2025agibot} & $640{\times}480$ & 30 & 113,466 & 2,649,181 & 1,648.2 \\
    AgiBotWorld2026 \citep{agibot2026world} & $640{\times}400$ & 30 & 15,639 & 491,535 & 306.8 \\
    BEHAVIOR-1K \citep{li2024behavior1k} & $720{\times}720$ & 30 & 20,085 & 2,747,516 & 1,726.6 \\
    EgoDex \citep{hoque2025egodex} & $1920{\times}1080$ & 30 & 281,924 & 1,195,012 & 695.1 \\
    EgoVerse \citep{punamiya2026egoverse} & $640{\times}480$ & 30 & 1,735 & 94,907 & 59.5 \\
    Galaxea \citep{jiang2025galaxea} & $1280{\times}720$ & 15 & 16,363 & 272,747 & 337.9 \\
    InternData-A1 (Genie1) \citep{tian2025interndata} & $640{\times}360$ & 30 & 50,287 & 256,153 & 152.5 \\
    RoboChallenge v2 \citep{yakefu2025robochallenge} & $640{\times}480$ & 30 & 22,451 & 399,916 & 248.3 \\
    \midrule
    Total (8 sources) & Mixed & 15--30 & 521,950 & 8,106,967 & 5,174.9 \\
    \bottomrule
  \end{tabularx}
\end{table}

\textbf{Calibration, normalization, and filtering.} Upstream quality gates verify video decoding, cross-modal frame alignment, finite poses, valid $\mathrm{SO}(3)$ rotations, and end-effector projections, while FFmpeg scene-cut detection prevents windows from crossing discontinuities. Source-specific metadata fixes correct frame conventions, transposed intrinsics, and reconstructed head-camera motion from chassis and torso kinematics (validated against optical flow), excluding subsets that lack head calibration, valid timestamps, or bimanual action annotations. Actions are stored in metric units (meters/frame); during Stage~2 multi-view and mobile training, translation channels ($\Delta x,\Delta y,\Delta z$) are scaled by $\sigma_{\mathrm{xyz}}=3.171\,\mathrm{mm/frame}$ while 6-D rotation and gripper channels remain at unit scale. Physical end-effector velocity filtering ($|\Delta\mathbf{p}|\cdot\mathrm{fps} > 0.951\,\mathrm{m/s}$) is applied to mobile and revisit curation but omitted from Stage~1 pretraining to preserve high-speed human-hand motion.

\textbf{Windowing, splitting, and Stage~2 mixture.} Matching the H3 video VAE's $17k{+}5$ frame cycle ($5k{+}2$ latents), Stage~1 slices 73-frame windows at stride 68 within each scene-cut-free segment, appending one end-aligned tail window $[L{-}73, L)$ whenever trailing frames remain so episode endings are not discarded (extended to 158 frames in Stage~2). Single-view RGB is resized via Lanczos resampling to $480{\times}832$ alongside native action maps (three-view spatial packing is detailed in \Cref{app:impl}). Each window caches its own first-frame visual anchor and joint image--text prompt embedding (BF16) to avoid first-frame mismatch on positive start offsets. Stage~2 fine-tuning samples from a pool of 520,473 158-frame windows combining three-view and head-only white-box renders (AgiBot, mobile, and RoboTwin) with five-source action-map windows, without stochastic caption dropout (\Cref{tab:stages}).

\textbf{Train--test isolation.} Stage~1 pretraining partitions all 521,950 eligible episodes into 94,161 video-disjoint clusters (90\%/10\%). Across subsequent fine-tuning stages, evaluation trajectories are excluded at the original-episode level---propagating across all derived camera views, white-box renders, and revisit clips---with building-level isolation for Matterport3D, sequence-level isolation for Sekai2, seed-disjoint splits for RoboTwin (200 held-out episodes), and disjoint physical layouts for real-robot trials. These splits govern all MoRA-World training stages on top of the frozen MiniMax~H3 backbone.

\textbf{Action-decoupled captioning.} Offline captioning runs \texttt{Qwen3-VL-8B-Instruct} at temperature $0.0$ on uniformly sampled frames (16 frames by default; 64 for long-horizon mobile episodes, resized to 360\,px width) to produce one objective declarative English paragraph (3--5 sentences, $\le 140$ words) describing static layout, fixtures, and object attributes, using non-conflicting source prompts only as weak object-identity hints (\Cref{fig:data-processing}). Automated auditing flags temporal narration, action/contact transitions, viewpoint language, speculation, and malformed text for one blind repair pass, recovering 85.8\% of flagged episodes and yielding 98.9\% overall pretraining coverage (97.6\%--99.99\% on post-training suites). On 17,736 AgiBotWorld2025 white-box episodes, captioning from a single head view rather than three-panel composites cuts Pass-1 generation failures from 6.38\% to 2.15\% and raises post-repair retention from 97.63\% to 99.25\% with comparable scene completeness.

\begin{figure}[!t]
  \centering
  \safegraphic[width=0.92\linewidth]{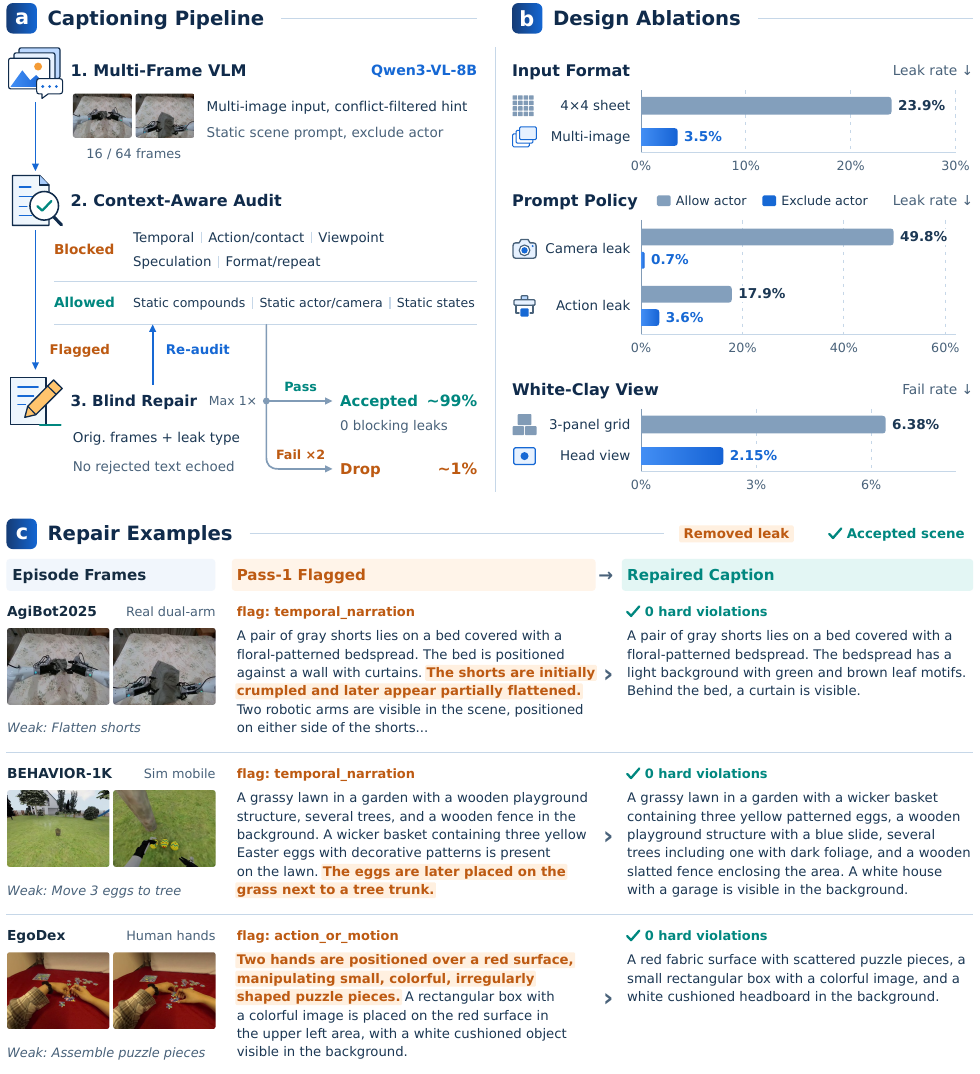}{0.54\textheight}
  \caption{\textbf{Action-decoupled scene captioning.} (a)~Offline pipeline combining multi-frame VLM captioning, context-aware auditing, and one-pass blind repair. (b)~Design ablations for input format, actor exclusion, and single head-view white-box captioning. (c)~Pass-1 temporal and action leak repairs across real dual-arm, simulated mobile, and human egocentric episodes.\label{fig:data-processing}}
\end{figure}

\subsection{Structural Guidance Production Details}
\label{app:whitebox-data}

\textbf{Agent-driven production.} As illustrated in \Cref{fig:whitebox-pipeline}, a coding agent (Codex with GPT-6 Astra) models each task once with human stage-gate sign-off before freezing a deterministic script for parallel multi-GPU rendering (MuJoCo EGL or Isaac Sim). Versioned embodiment alignments are reused per dataset (\textbf{L2}); Hunyuan3D-2.1 meshes or primitives are scaled to wrist-view finger-to-object proportions at contact (\textbf{L3}); and tabletop heights and container poses are fitted from lowest grasp fingertips and first-frame head segmentations (\textbf{L4}). Object motion is driven by a shared gripper-state FSM (approach, grasp, hold, release) without per-video tuning, validated on a 5-episode pilot before batch execution.

\begin{figure}[!t]
  \centering
  \safegraphic[width=0.94\linewidth]{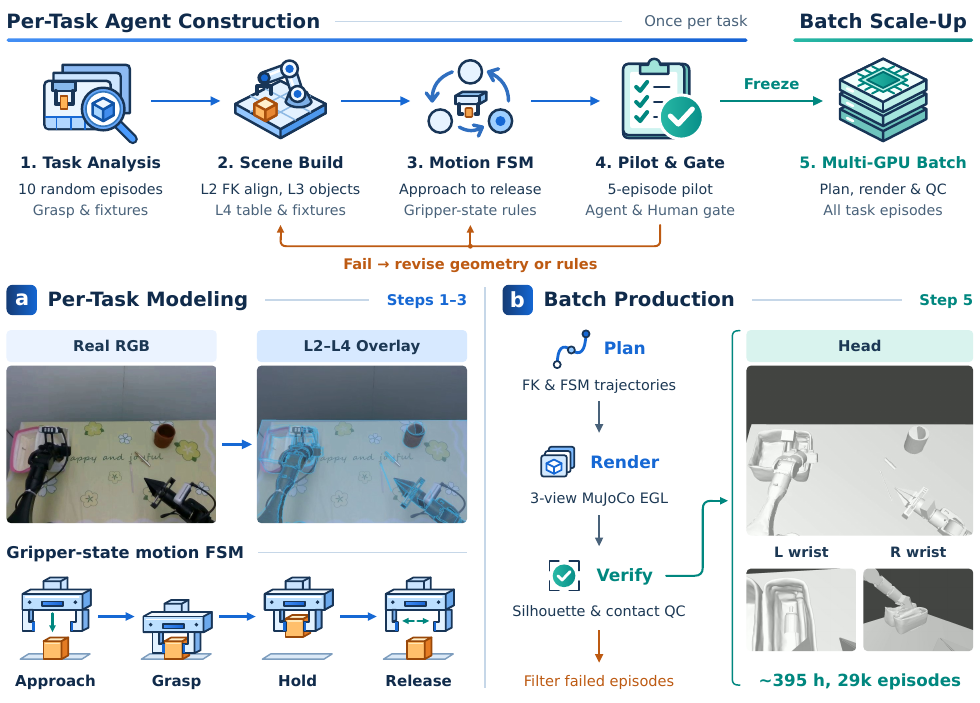}{0.35\textheight}
  \caption{\textbf{Agent-driven batch white-box construction and quality control.} Top: a coding agent models and validates each task once (Steps~1--4) before freezing a deterministic script for parallel multi-GPU scale-up (Step~5). (a)~Per-task L2--L4 scene overlay and gripper-state motion FSM (approach, grasp, hold, release). (b)~Batch FK/FSM planning, three-view MuJoCo EGL rendering, and automated QC yielding $\sim$395\,h (29k episodes) of white-box supervision.\label{fig:whitebox-pipeline}}
\end{figure}

\textbf{Quality control, artifacts, and token cost.} Every episode passes four automated checks: (i)~arm alignment via SAM2 across three views (median precision $\ge 0.85$, median local IoU $\ge 0.6$, median centroid offset $\le 15$\,px); (ii)~grasp contact during holds (finger--object gap $\le 3$\,mm, penetration $\le 2$\,mm, drift checks); (iii)~three-view object alignment (median SAM2 local IoU $\ge 0.6$, worst-10\% frames $\ge 0.3$, median centroid offset $\le 20$\,px); and (iv)~neutral white/gray color verification. Stored artifacts include real and L2--L4 three-view videos, head L1 action maps, replayable MuJoCo/Isaac Sim and Blender scenes, and versioned QC metadata. Median incremental per-task agent cost (including cached input, excluding one-off dataset calibration and batch rendering) is 0 tokens for L1, $\sim$19M for L2, $\sim$91M for L3, and $\sim$153M for L4.

\subsection{Camera-Revisit Corpus Details}
\label{app:revisit-data}

\Cref{tab:revisit-sources} summarizes the six camera-revisit collections referenced in \Cref{sec:revisit-data}. For a candidate return frame $r$ in a clip starting at anchor frame $s$, view coverage $V_r(t)\in[0,1]$ is the fraction of a $16\times 10$ frustum grid spanning the upper 65\% of frame $r$ (evaluated at reference depths $d\in\{1,2\}\,\mathrm{m}$) that projects inside the camera frustum at frame $t$. Aligned to 17-frame autoregressive chunks, a revisit event requires: (i)~low anchor overlap $V_r(s)\le V_{\mathrm{lo}}$, (ii)~an away interval $[a,b)$ with $V_r(t)\le V_{\mathrm{lo}}$ lasting at least $N_{\mathrm{rec}}=85$ frames (exceeding the 68-frame recent context window), and (iii)~earlier distant evidence $E$ prior to $[a,b)$ with $V_r(t)\ge V_{\mathrm{hi}}$, using thresholds $V_{\mathrm{lo}}=0.4$ ($0.5$ on wider-FoV Galaxea) and $V_{\mathrm{hi}}=0.7$.

To quantify the fraction of returning pixels that must be recalled strictly from long-term memory, let $\mathcal{G}_{\mathrm{in}}$ denote the 126 border-trimmed interior points of the grid, and for depth $d$ and frame set $I$, let $\mathcal{V}_d(I)\subseteq\mathcal{G}_{\mathrm{in}}$ denote the subset projecting inside the camera frustum of at least one frame $t\in I$. Indexing consecutive 17-frame return chunks $T_k = [b + 17k,\, b + 17k + 17)$ from return onset $b$ through chunk $T_{k_r}$ containing $r$, with causal context $Q_k = \{s\} \cup [b + 17k - N_{\mathrm{rec}},\, b + 17k)$, the memory-dependent fraction is defined as
\begin{equation}
  M_{\mathrm{evt}} = \min_{d \in \{1,2\}\,\mathrm{m}} \frac{1}{|\mathcal{G}_{\mathrm{in}}|} \left|\, \bigcup_{k=0}^{k_r} \Bigl(\bigl(\mathcal{V}_d(T_k) \cap \mathcal{V}_d(E)\bigr) \setminus \mathcal{V}_d(Q_k)\Bigr) \,\right|.
  \label{eq:mevt}
\end{equation}
Taking the minimum over $d\in\{1,2\}\,\mathrm{m}$ yields a conservative lower bound without ground-truth depth. Overlapping events within an episode are deduplicated by selecting the earliest return reaching 90\% of the group-maximum $M_{\mathrm{evt}}$.

\textbf{Mining calibration and panoramic synthesis.} Coarse-to-fine temporal screening accelerates evaluation of \Cref{eq:mevt} over mined robot trajectories covering both rotational and translational departures, after dropping blank reference frames and high-velocity end-effector anomalies ($>0.95\,\mathrm{m/s}$). Source-specific synchronization corrects video-to-proprioception lag on Galaxea and refines head-camera calibration on ManipArena. For panoramic synthesis, depth-screened indoor Matterport3D panoramas render loop and reverse rotations at 24\,fps (away coverage $\le 0.05$ for $\ge 101$ frames, return coverage $\ge 0.7$ for $\ge 0.3$\,s), while Sekai2 walking sequences apply multi-view plane-sweep depth, bidirectional consistency checks, and photographer masking to synthesize clean parallax revisits (\Cref{tab:revisit-sources}).

\begin{table}[!t]
  \centering
  \small
  \caption{\textbf{Camera-revisit corpus.} Six collections curated for view-memory supervision; training stages sample from these pools (\Cref{tab:stages}) while excluding held-out evaluation trajectories and buildings. Hours report unique footage after unioning overlapping revisit intervals within each source video.\label{tab:revisit-sources}}
  \begin{tabularx}{\linewidth}{>{\raggedright\arraybackslash}X >{\raggedright\arraybackslash}p{4.3cm} r r c}
    \toprule
    Source & Regime & Clips & Hours & Med.\ $M_{\mathrm{evt}}$ \\
    \midrule
    BEHAVIOR-1K \citep{li2024behavior1k} & Mined (sim) & 46,104 & 373.7 & 0.51 \\
    Galaxea \citep{jiang2025galaxea} & Mined (real mobile) & 2,322 & 16.7 & 0.37 \\
    AgiBotWorld2025 \citep{bu2025agibot} & Mined (real dual-arm) & 1,088 & 13.8 & 0.58 \\
    ManipArena \citep{sun2026maniparena} & Mined (real mobile) & 1,385 & 17.3 & 0.60 \\
    Matterport3D \citep{chang2017matterport3d} & Synthesized (static pano) & 17,494 & 145.6 & -- \\
    Sekai2 \citep{he2026sekai2} & Synthesized (moving pano) & 2,282 & 16.7 & 0.66 \\
    \midrule
    Total & 4 mined + 2 synthesized & 70,675 & 583.8 & -- \\
    \bottomrule
  \end{tabularx}
\end{table}

\subsection{Failure and Exploration Corpus Details}
\label{app:failure-data}

\Cref{tab:failure-corpus} aggregates the RoboTwin and GenManip simulated corpora across the three behavior regimes introduced in \Cref{sec:failure-data}, totaling 42,005 verified episodes (134.93\,h; 29,090 strictly non-succeeding episodes / 90.88\,h across terminal failures and exploration). \Cref{fig:failure-data} illustrates representative trajectories and the geometry-locked re-rendering pipeline.

\begin{table}[!t]
  \centering
  \small
  \caption{\textbf{Failure, perturbed-execution, and exploration corpus breakdown.} Hours are rounded to 0.1\,h (exact combined total: 134.93\,h, including 29,090 strictly non-succeeding episodes / 90.9\,h).\label{tab:failure-corpus}}
  \begin{tabularx}{\linewidth}{>{\raggedright\arraybackslash}X r r r r r r}
    \toprule
    & \multicolumn{2}{c}{RoboTwin} & \multicolumn{2}{c}{GenManip} & \multicolumn{2}{c}{Combined} \\
    \cmidrule(lr){2-3}\cmidrule(lr){4-5}\cmidrule(lr){6-7}
    Regime & Ep. & h & Ep. & h & Ep. & h \\
    \midrule
    Terminal failures & 12,633 & 28.7 & 7,947 & 34.8 & 20,580 & 63.4 \\
    Perturbed \& recovery & 12,915 & 44.0 & -- & -- & 12,915 & 44.0 \\
    Free-space exploration & 3,063 & 12.0 & 5,447 & 15.4 & 8,510 & 27.5 \\
    \midrule
    Total & 28,611 & 84.7 & 13,394 & 50.2 & 42,005 & 134.9 \\
    \bottomrule
  \end{tabularx}
\end{table}

\textbf{RoboTwin subset.} Collected in SAPIEN \citep{mu2025robotwin,chen2025robotwin2} across 45 bimanual tasks with randomized backgrounds, clutter, table heights, and lighting (excluding nominal demonstrations), this subset covers terminal failures (missed grasps, slips, placement and mid-air drops, and workspace-boundary topples), perturbed executions and recoveries (hesitation, trajectory noise, detours, and miss-then-regrasp), and zero-contact wide Cartesian sweeps. Each episode logs 250\,Hz physics contact events, 50\,Hz actions, and 16\,fps synchronized three-view ($1280{\times}720$) RGB, white-box, and metric depth streams, deduplicated by trajectory fingerprint. A held-out set of 200 RoboTwin episodes (90 non-succeeding, 110 perturbed/recovery) is reserved without task-seed overlap.

\begin{figure}[!t]
  \centering
  \safegraphic[width=\linewidth,height=0.718\textheight,keepaspectratio]{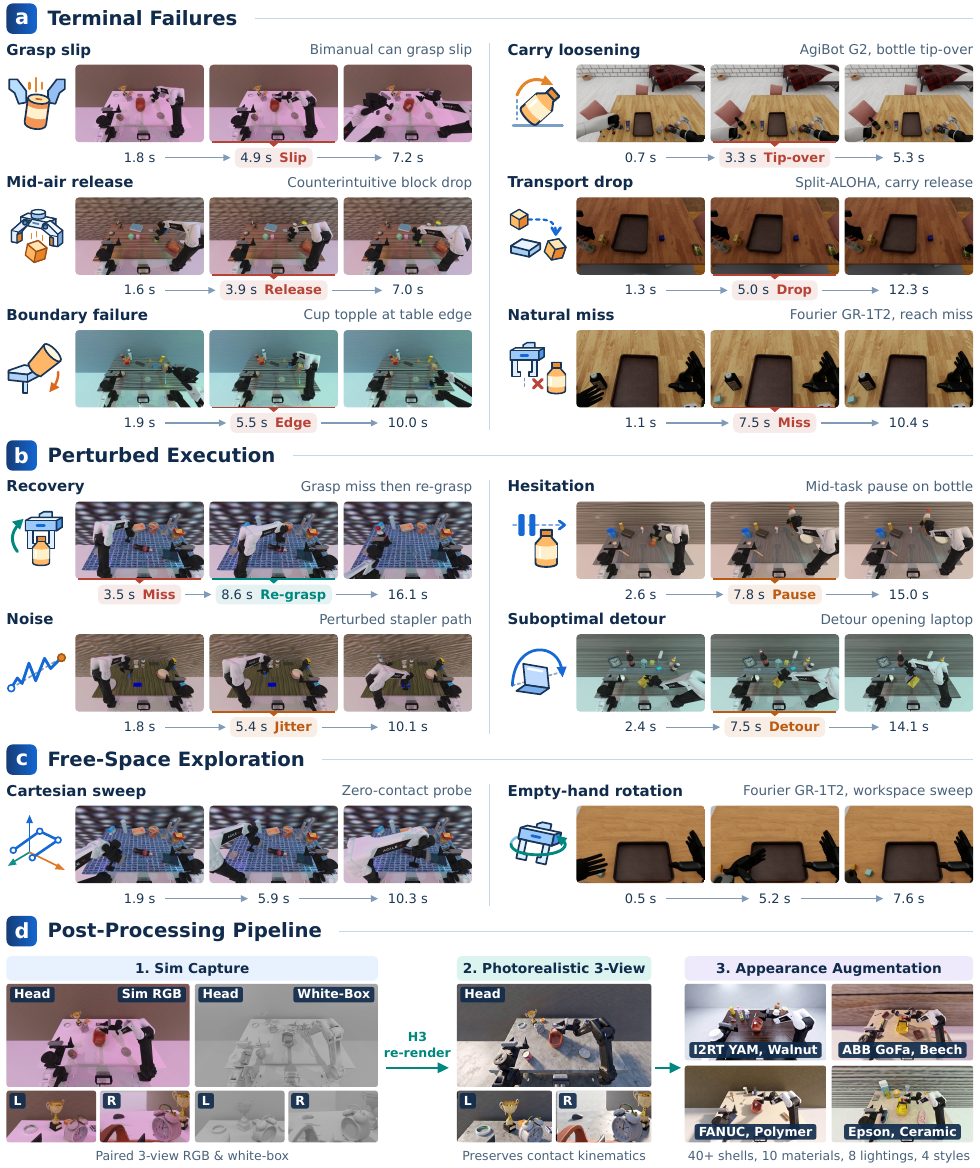}{0.74\textheight}
  \caption{\textbf{Simulated failure, perturbed-execution, and exploration taxonomy.} (a)~Six terminal interaction and boundary failure modes supervising broken contact physics. (b)~Four perturbed-execution and recovery behaviors leading to eventual task completion. (c)~Contact-free Cartesian sweeps and empty-hand $\mathrm{SO}(3)$ exploration across diverse embodiments and rooms. (d)~Three-stage post-processing pipeline applying geometry-locked H3 re-rendering and appearance augmentation while preserving contact kinematics.\label{fig:failure-data}}
\end{figure}

\textbf{GenManip subset.} Collected in Isaac Sim via GenManip \citep{gao2025genmanip} at 30\,fps three-view (240\,Hz physics) across 25 ProcTHOR, iTHOR, and RoboCasa rooms, this subset spans 10 embodiments ($\approx 5.0$\,h each): OpenArm Bimanual, Morphic~v12, AgiBot~G2 (OmniPicker), Lift2, Fourier~GR-1T2, Rokae~(RG75), AgileX Cobot Magic~v1, RealMan~AIDAL, ARX~X7S, and Split-ALOHA. Failures combine natural misses with scripted grasp offsets and post-lift grip loosening, while exploration executes empty-hand Haar-$\mathrm{SO}(3)$ waypoint sweeps; every episode retains its true terminal observation with automated physical verification.
\endgroup

%% file: articles/C_omp_details.tex
\clearpage
\section{OMP Implementation and Evaluation Protocols}
\label{app:omp}

\textbf{Scene representation.}
The planner, simulator, and renderer share a scene model specifying body frames, articulations, collision geometry, masses, surfaces, and cameras. Robot kinematics and camera parameters are fixed across tasks on each platform. We reconstruct object geometry and initial poses for each task and inspect contact surfaces and joint axes separately.

\textbf{Multi-view silhouette alignment.}
For fruit sorting, we project each object's convex parts using the extrinsics and intrinsics $(\mathbf{T}_v,\mathbf{K}_v)$ to obtain a predicted silhouette $\hat{M}_v$ in view $v$. We include only views with an observed mask $M_v$ and exclude invalid and occluded regions. We fit the object parameters by minimizing
\begin{equation}
  \mathcal{L}_{\mathrm{fit}} = \frac{1}{|\mathcal{V}|}\sum_{v\in\mathcal{V}}\!\left[\bar{d}_{\mathrm{Chamfer}}(\hat{M}_v,M_v)+4\bigl(1-\operatorname{IoU}(\hat{M}_v,M_v)\bigr)\right]+\lambda_s\|\log\boldsymbol{\alpha}\|_2^2,
  \label{eq:omp-sil}
\end{equation}
where $\mathcal{V}$ is the set of visible views and $\boldsymbol{\alpha}$ contains the fitted scale factors. The contour term aligns object boundaries, the overlap term aligns occupied image regions, and the scale prior discourages excessive deformation. With morphological boundaries $\partial\hat{M}_v$ and $\partial M_v$, the normalized symmetric contour distance is
\begin{equation}
  \bar{d}_{\mathrm{Chamfer}}(\hat{M}_v,M_v)=\frac{1}{2s_v}\left(\operatorname{mean}_{p\in\partial\hat{M}_v}\min\!\bigl(d(p,\partial M_v),12s_v\bigr)+\operatorname{mean}_{q\in\partial M_v}\min\!\bigl(d(q,\partial\hat{M}_v),12s_v\bigr)\right),
\end{equation}
where $d$ is the Euclidean distance transform in pixels and $s_v=\operatorname{clip}(\sqrt{|M_v|}/42,1.0,3.2)$. In \Cref{eq:omp-sil}, we set $\lambda_s=0.045$. We use Powell's method to estimate planar translation, object-specific scale parameters, and yaw for selected asymmetric objects. We keep the initial estimate if optimization fails to reduce the objective. Across the 14 visible object--view pairs in the fruit-sorting demonstration, fitting reduces mean contour error from 7.97\,px to 4.55\,px and increases mask IoU from 0.626 to 0.773. These values measure alignment in the reference layout only.

\textbf{Layout sampling.}
We sample poses subject to the footprints of objects, receptacles, and fixtures. We fix yaw at zero for circular objects and sample it from $[-90^\circ,90^\circ)$ for objects with half-turn symmetry and $[-180^\circ,180^\circ)$ for asymmetric objects. We check rotated footprints, insertion clearance, visibility, and inverse kinematics for all required contacts. The default margins are 0.08\,rad from joint limits and 24 pixels from image boundaries. Near workspace boundaries we use view-specific margins. We select feasible candidates across positions and orientations, accounting for angular periodicity and retaining the prescribed number of assignments per arm.

\textbf{Motion planning and physical verification.}
We compute candidate grasps from principal directions, cross-sectional widths, and volume-weighted object centers. The extent of the grasped object and the rim and floor heights of the receptacle determine the required transport and release clearances. We first test a direct path and search for a detour if it is obstructed. Collision checks include the wrist cameras. During contact, PhysX executes joint targets at 50\,Hz with five 4\,ms integration steps per command. After initialization, object poses evolve under simulated dynamics. We record measured states, commands, and task completion at each stage and repeat the execution in a freshly initialized scene.

\textbf{Renderer initialization and action alignment.}
Let $T$ denote the number of frames aligned with the actions. We prepend $K=47$ initialization frames and append the smallest nonnegative padding $P$ such that the total length $N=K+T+P$ satisfies $(N-5)\bmod 17=0$. We reject sequences outside the renderer's supported range. During initialization, relocated rigid objects follow cosine-eased translations and shortest-arc quaternion interpolation. Robot link poses are fixed or computed by forward kinematics. We require a mask IoU of at least 0.97 between the end of the prefix and the start of execution. For recovery demonstrations, we repeat the reconstructed initial state and use the corresponding real images as appearance references. In both cases, only frames $[K,K+T)$ enter the training sequence.

\textbf{Temporal alignment and evaluation splits.}
We reload each episode with LeRobot to check frame counts, action chunk boundaries, and synchronization between the three camera streams and the 14-dimensional states and commands. We collect recovery states from designated trials on layouts disjoint from the evaluation set and check command continuity at each recovery point.

\input{articles/omp-mobile}

%% file: articles/omp-mobile.tex
\clearpage
\begingroup
\setlength{\parskip}{0.90em}
\linespread{1.06}\selectfont
\setlength{\floatsep}{16pt plus 2pt minus 2pt}
\setlength{\textfloatsep}{18pt plus 2pt minus 2pt}
\renewcommand{\arraystretch}{1.52}
\subsection{Mobile Manipulation with a Non-Empty Bin}
\label{app:omp-litter}
\textbf{Training protocol.}
We fine-tune the base policy on 42 OMP trajectories. In each trajectory the left gripper lifts a bin that already contains litter and the right gripper picks up the bottle and deposits it in the bin. We update all parameters for 5,000 steps with a global batch size of 32 and a prediction horizon of 50 actions. We sample the control delay uniformly from 0 to 12 steps.

\begin{figure}[!t]
  \centering
  \includegraphics[width=\linewidth]{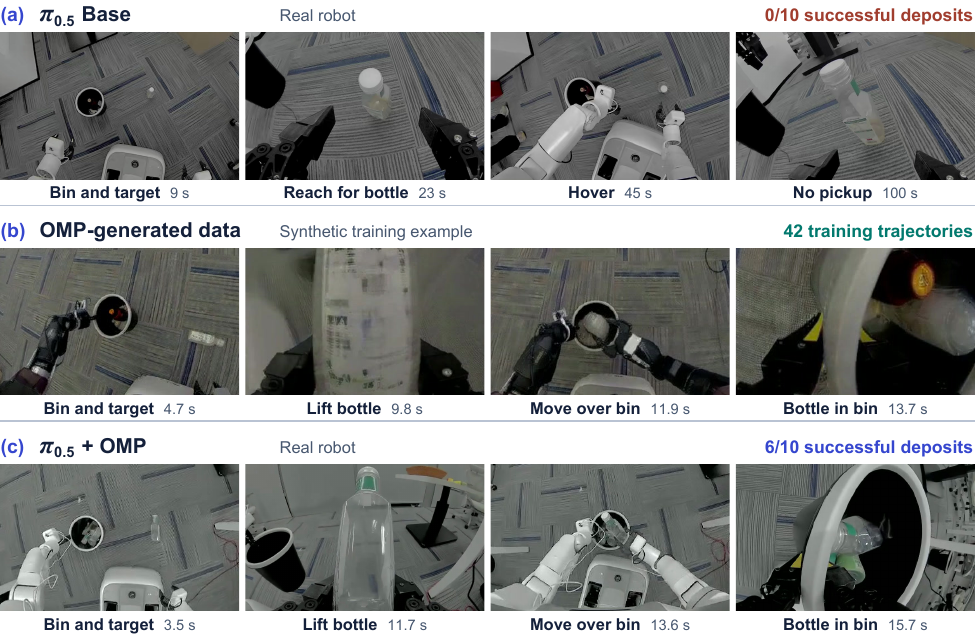}
  \caption{\textbf{Litter collection with a non-empty bin.} (a)~The base policy leaves the bottle on the floor. (b)~An OMP demonstration shows the pickup and deposit. (c)~The fine-tuned policy deposits the bottle in the non-empty bin. Times are relative to the start of each sequence.\label{fig:omp-litter}}
\end{figure}

\textbf{Success criteria and results.}
Both policies receive the instruction \texttt{pick up litter from the ground}. A pickup requires lifting the bottle off the floor. A successful deposit requires the bottle to remain in the bin after release. The base policy lifts the bottle in one of ten trials and completes no deposits. After fine-tuning, the policy lifts the bottle in nine trials and completes six deposits (\Cref{tab:omp-litter-trials}). \Cref{fig:omp-litter} shows representative real-robot trials before and after fine-tuning, alongside an OMP-generated demonstration.

\begin{table}[!t]
  \centering\small
  \caption{\textbf{Trial outcomes with a non-empty bin.} S denotes a successful deposit, P a pickup without a successful deposit and N no observed pickup. The pickup count includes successful deposits.\label{tab:omp-litter-trials}}
  \begin{tabular*}{\linewidth}{@{\extracolsep{\fill}}lcccccccccccc@{}}
    \toprule
    Policy & \makebox[1em]{1} & \makebox[1em]{2} & \makebox[1em]{3} & \makebox[1em]{4} & \makebox[1em]{5} & \makebox[1em]{6} & \makebox[1em]{7} & \makebox[1em]{8} & \makebox[1em]{9} & \makebox[1em]{10} & Pickups & Deposits \\
    \midrule
    $\pi_{0.5}$ Base & N & N & P & N & N & N & N & N & N & N & 1/10 & 0/10 \\
    $\pi_{0.5}$ + OMP & S & S & S & S & P & S & N & P & P & S & 9/10 & \textbf{6/10} \\
    \bottomrule
  \end{tabular*}\par
\end{table}

\clearpage
\subsection{Mobile Manipulation with a Tipped Bin}
\label{app:omp-tipped}
\textbf{Training protocol.}
We fine-tune a separate copy of the same base policy on 90 OMP trajectories. Each trajectory begins with the bin on its side. The left gripper rights the bin before the right gripper deposits the bottle. We update all parameters for 10,000 steps using the same batch size, prediction horizon, and control delay distribution as in \Cref{app:omp-litter}.

\begin{figure}[!t]
  \centering
  \includegraphics[width=\linewidth]{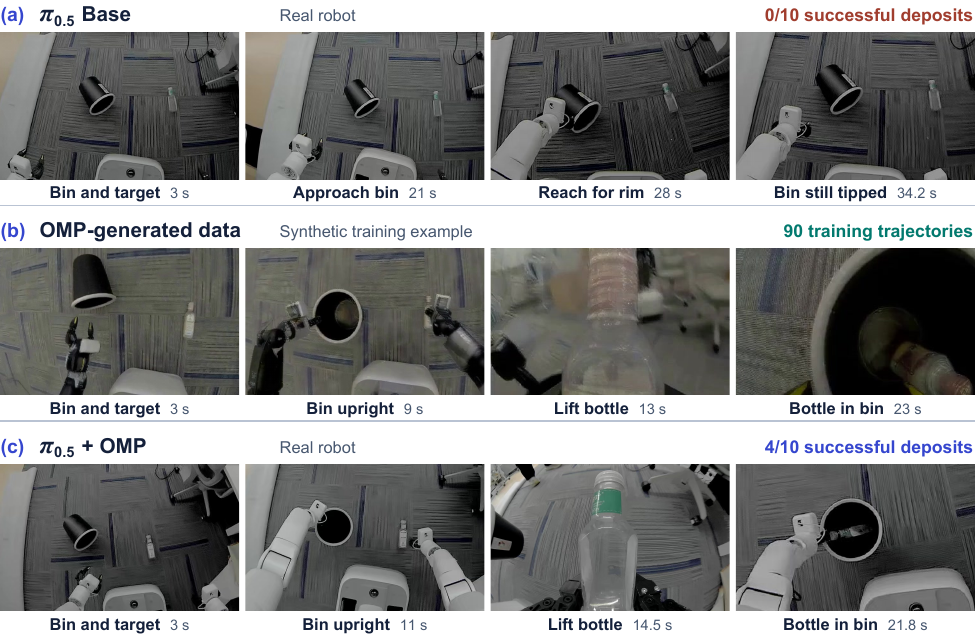}
  \caption{\textbf{Litter collection with a tipped bin.} (a)~The base policy reaches toward the rim but leaves the bin on its side. (b)~An OMP demonstration shows how to right the bin before collecting the bottle. (c)~The fine-tuned policy completes both steps. Times are relative to the start of each sequence.\label{fig:omp-tipped}}
\end{figure}

\textbf{Success criteria and results.}
Both policies receive the instruction \texttt{pick up litter from the ground}. Success requires both righting the bin and depositing the bottle. The base policy makes no pickups in ten trials. After fine-tuning, the policy picks up the bottle in seven trials and completes both steps in four (\Cref{tab:omp-tipped}). In three trials, the policy lifts the bottle but fails to complete the deposit. \Cref{fig:omp-tipped} shows how the fine-tuned policy rights the bin before picking up and depositing the bottle.

\begin{table}[!t]
  \centering\small
  \caption{\textbf{Trial outcomes with a tipped bin.} S denotes a successful deposit, P a pickup without a successful deposit and N no observed pickup. The pickup count includes successful deposits.\label{tab:omp-tipped}}
  \begin{tabular*}{\linewidth}{@{\extracolsep{\fill}}lcccccccccccc@{}}
    \toprule
    Policy & \makebox[1em]{1} & \makebox[1em]{2} & \makebox[1em]{3} & \makebox[1em]{4} & \makebox[1em]{5} & \makebox[1em]{6} & \makebox[1em]{7} & \makebox[1em]{8} & \makebox[1em]{9} & \makebox[1em]{10} & Pickups & Deposits \\
    \midrule
    $\pi_{0.5}$ Base & N & N & N & N & N & N & N & N & N & N & 0/10 & 0/10 \\
    $\pi_{0.5}$ + OMP & P & S & S & S & P & P & N & N & S & N & 7/10 & \textbf{4/10} \\
    \bottomrule
  \end{tabular*}\par
\end{table}

\FloatBarrier
\endgroup